\documentclass[10pt,twocolumn,letterpaper]{article}

\usepackage[pagenumbers]{cvpr} 

\usepackage{xspace}
\newcommand{\paper}{NeuRender\xspace}

\usepackage{graphicx}
\usepackage{tikz}
\usepackage{colortbl}
\usepackage{tabularx}
\usepackage{siunitx}
\usepackage{pifont}
\usepackage{marvosym} 
\usepackage{fvextra}
\usepackage[framemethod=default]{mdframed}
\newcommand{\cmark}{\textcolor{s2rGreen!70!black}{\ding{51}}}
\newcommand{\xmark}{\textcolor{s2rRose!85!black}{\ding{55}}}
\usetikzlibrary{arrows.meta,positioning,fit,calc}
\definecolor{s2rBlue}{RGB}{45, 105, 163}
\definecolor{s2rOurs}{HTML}{0D9488}
\definecolor{s2rOursText}{HTML}{0F766E}
\definecolor{s2rOursPale}{HTML}{E6F7F4}
\colorlet{s2rTeal}{s2rOurs}
\newcommand{\oursname}[1]{\textcolor{s2rOursText}{#1}}

\newcommand{\ourmetric}[1]{\textcolor{s2rOursText}{#1}}
\definecolor{s2rGreen}{RGB}{91, 142, 70}
\definecolor{s2rAmber}{RGB}{190, 126, 45}
\definecolor{s2rRose}{RGB}{178, 78, 91}
\definecolor{s2rInk}{RGB}{35, 42, 52}
\definecolor{s2rSoft}{RGB}{245, 247, 250}
\definecolor{s2rTableHeader}{RGB}{224, 235, 246}
\definecolor{s2rTableExternal}{RGB}{244, 246, 249}
\colorlet{s2rTableInternal}{s2rOursPale}
\definecolor{s2rTableSpecialized}{RGB}{250, 240, 224}
\colorlet{s2rTableOurs}{s2rOursPale}
\colorlet{s2rTableOursRow}{s2rOursPale}
\colorlet{s2rTableMainOursRow}{s2rOursPale}
\definecolor{s2rStreamingBest}{RGB}{210, 236, 199}
\definecolor{s2rStreamingSecond}{RGB}{235, 246, 229}
\definecolor{s2rDiagnosticBest}{RGB}{218, 232, 247}
\newcommand{\streambest}[1]{\underline{\textbf{#1}}}
\newcommand{\streamsecond}[1]{\underline{#1}}

\definecolor{s2rTaskRender}{RGB}{0, 114, 178}
\definecolor{s2rTaskEdit}{RGB}{213, 94, 0}
\definecolor{s2rTablePending}{RGB}{245, 245, 245}
\definecolor{s2rPendingInk}{RGB}{100, 100, 100}
\newcommand{\inputTaskColor}{s2rTaskRender}

\newcommand{\taskEdit}{\textcolor{s2rTaskEdit}{Video editing}}

\newcommand{\methodwithtask}[3]{{%
    \ifx#2\taskEdit
        \renewcommand{\inputTaskColor}{s2rTaskEdit}%
    \else
        \renewcommand{\inputTaskColor}{s2rTaskRender}%
    \fi
    #1#3}}

\definecolor{s2rTagRef}{RGB}{105, 112, 122}
\definecolor{s2rTagInput}{RGB}{38, 132, 104}
\definecolor{s2rTagArch}{RGB}{47, 102, 168}
\definecolor{s2rTagDrop}{RGB}{42, 128, 145}
\definecolor{s2rTagInfer}{RGB}{184, 119, 38}
\definecolor{s2rTagPrompt}{RGB}{137, 82, 142}

\newcommand{\vlmpromptfont}{\fontsize{6pt}{6.8pt}\selectfont}
\usepackage[most]{tcolorbox}
\colorlet{s2rPromptGray}{s2rInk!55}

\newtcblisting{vlmprompt}[5]{
    enhanced, breakable, listing only,
    colback=#2!4, colupper=s2rInk, colframe=#2!80!black, coltitle=white, colbacktitle=#2!80!black,
    boxrule=0.5pt, arc=2pt, left=3pt, right=3pt, top=2pt, bottom=2pt,
    toptitle=1pt, bottomtitle=1pt,
    fonttitle=\sffamily\bfseries\footnotesize,
    title={#1\hfill\colorbox{white}{\color{#2!80!black}\scriptsize\sffamily\bfseries #3}},
    before upper={{\sffamily\scriptsize\color{#2!70!black}\textbf{Input:} #4\par\vspace{1pt}}},
    listing options={basicstyle=\vlmpromptfont\ttfamily\color{s2rInk}, escapeinside={(*@}{@*)}, breaklines=true,
        breakatwhitespace=true, columns=fullflexible, keepspaces=true,
        upquote=true, postbreak={}, breakindent=6pt,
        literate={—}{{\textemdash}}1 {–}{{\textendash}}1 {’}{{'}}1},
    after upper={\if\relax\detokenize{#5}\relax\else\par\vspace{1pt}{\sffamily\tiny\color{s2rInk!60}Prompt version: \texttt{#5}}\fi},
}
\newcommand{\mainAblationStyle}{%
    \footnotesize
    \setlength{\tabcolsep}{3pt}%
    \renewcommand{\arraystretch}{1.2}%
    \sisetup{detect-weight=true, mode=text, group-digits=false,
        round-mode=places, round-half=up, round-pad=true,
        table-number-alignment=center}}
\newcommand{\mainAblationScore}[1]{%
    \tablenum[table-format=1.2, round-precision=2]{#1}}
\newcommand{\mainAblationDepth}[1]{%
    \tablenum[table-format=1.4, round-precision=4]{#1}}

\newcommand{\ablationBest}[1]{\underline{\textbf{#1}}}

\newcommand{\compactAblationScore}[2]{%
    \if\relax\detokenize{#2}\relax
        #1%
    \else
        \begin{tabular}[t]{@{}r@{}}#1\\[-3pt]{\fontsize{6}{7}\selectfont #2}\end{tabular}%
    \fi}

\newmdenv[
    linecolor=s2rBlue!70!black,
    backgroundcolor=s2rBlue!4,
    linewidth=0.6pt,
    roundcorner=2pt,
    leftmargin=0pt,
    rightmargin=0pt,
    innerleftmargin=2mm,
    innerrightmargin=2mm,
    innertopmargin=1.5mm,
    innerbottommargin=1.5mm,
    skipabove=6pt,
    skipbelow=8pt,
    splittopskip=1.5mm,
    splitbottomskip=1.5mm,
    frametitle={Evaluator prompt},
    frametitlefont=\bfseries\color{s2rInk},
    frametitleaboveskip=1.5mm,
    frametitlebelowskip=1mm,
    frametitlerule=true,
    frametitlerulecolor=s2rBlue!35,
    frametitlerulewidth=0.4pt
]{vlmpromptbox}

\usepackage{placeins}
\AtBeginDocument{%
}

\definecolor{cvprblue}{rgb}{0.21,0.49,0.74}
\usepackage[pagebackref,breaklinks,colorlinks,allcolors=cvprblue]{hyperref}
\def\confName{CVPR}
\def\confYear{2027}

\title{NeuRender: Photorealistic Generative Rendering from Engine Signals}

\author{
Mahesh Reddy$^{1}$\quad
Puria Azadi Moghadam$^{2,*}$\quad
Ramin Nakhli$^{1}$\quad
Ruan Erasmus$^{1}$\\
Antoine Mercier$^{1}$\quad
Fatih Porikli$^{1}$\quad
Guillaume Berger$^{1}$\\[4pt]
$^{1}$Qualcomm AI Research$^{\dagger}$\quad
$^{2}$University of British Columbia
}

\makeatletter
\g@addto@macro\@maketitle{%
    \begin{center}
        \includegraphics[width=\textwidth]{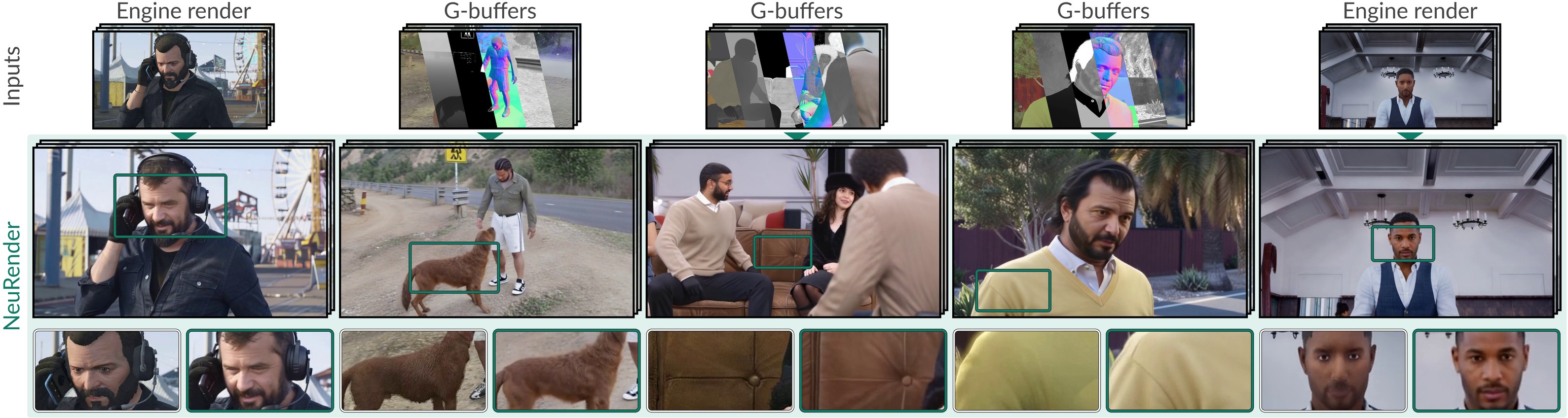}
        \captionof{figure}{\textbf{Photorealistic renderer from engine signals.}
        \textit{NeuRender} turns G-buffers (slices: base color, depth, metallic,
        normal, roughness, shading) or the engine render into photorealistic
        renderings, generated causally, keeping layout and motion while replacing the synthetic look.
        Stacked frames: successive outputs; close-ups: engine render (white) vs.\
        \textit{NeuRender} (teal).}
        \label{fig:teaser}
    \end{center}%
}
\makeatother

\begin{document}
\edef\restoreMainFloatLayout{%
    \noexpand\setcounter{topnumber}{\number\value{topnumber}}%
    \noexpand\setcounter{bottomnumber}{\number\value{bottomnumber}}%
    \noexpand\setcounter{totalnumber}{\number\value{totalnumber}}%
    \noexpand\setcounter{dbltopnumber}{\number\value{dbltopnumber}}%
    \noexpand\renewcommand\noexpand\topfraction{\topfraction}%
    \noexpand\renewcommand\noexpand\bottomfraction{\bottomfraction}%
    \noexpand\renewcommand\noexpand\textfraction{\textfraction}%
    \noexpand\renewcommand\noexpand\floatpagefraction{\floatpagefraction}%
    \noexpand\renewcommand\noexpand\dbltopfraction{\dbltopfraction}%
    \noexpand\renewcommand\noexpand\dblfloatpagefraction{\dblfloatpagefraction}%
    \noexpand\setlength\noexpand\textfloatsep{\the\textfloatsep}%
    \noexpand\setlength\noexpand\dbltextfloatsep{\the\dbltextfloatsep}%
}
\makeatletter
\let\mainOriginalTableFloatType\ftype@table
\let\ftype@table\ftype@figure
\g@addto@macro\restoreMainFloatLayout{\let\ftype@table\mainOriginalTableFloatType}
\makeatother
\setcounter{topnumber}{3}
\setcounter{bottomnumber}{2}
\setcounter{totalnumber}{5}
\setcounter{dbltopnumber}{2}
\renewcommand\topfraction{0.92}
\renewcommand\bottomfraction{0.85}
\renewcommand\textfraction{0.08}
\renewcommand\floatpagefraction{0.8}
\renewcommand\dbltopfraction{0.92}
\renewcommand\dblfloatpagefraction{0.8}

\maketitle
{\let\thefootnote\relax\footnotetext{$^{*}$Work done at Qualcomm AI Research during an internship.\quad
$^{\dagger}$Qualcomm AI Research is an initiative of Qualcomm Technologies, Inc.}}

\begin{abstract}
Real-time rendering has made great progress toward photorealism, yet
indirect illumination, translucency, and detailed material appearance
still demand costly approximations or artist authoring. Video diffusion models instead learn realistic appearance from real videos, suggesting that learned appearance could complement explicit engine simulation. We present NeuRender, a streaming generative renderer that maps engine signals to photorealistic video. It accepts the two common engine signals: G-buffers, per-pixel maps of geometry and materials, and the engine render, its final output frame. Such signals rarely come with a real-world counterpart, so we derive them from real videos: each video, kept as the target, yields an aligned engine-style render, its estimated G-buffers, and an optional shading residual that conveys lighting details. Trained on these pairs, a single model handles either input signal and renders causally in a few steps. On real-video, game, and synthetic benchmarks and on NeuRender-Unreal, our benchmark of native engine output, NeuRender balances realism and input fidelity better than recent approaches. It tolerates incomplete G-buffers, and joint training beats separate single-mode models in fidelity. NeuRender is a step toward learned photorealistic real-time rendering.
\par
\end{abstract}
    
\section{Introduction}

Photorealistic imagery has long been a central goal of computer graphics.
Real-time renderers, from game engines~\citep{unrealengine,unity} to
simulators, combine physically based materials~\citep{pharr2023pbrt},
dynamic lighting, ray tracing, and temporal reconstruction into capable
pipelines~\citep{akenine2018realtime,haines2019raytracinggems,bitterli2020restir}.
Yet photographic appearance remains elusive: global illumination, soft
shadows, glossy reflections, participating media, subsurface scattering,
and hair and fabric are difficult to model accurately and costly to
simulate in real time. We refer to any such conventional renderer as an
\emph{engine}. Practical pipelines therefore rely on approximations, heuristics, and
denoisers, and much engineering effort goes into reproducing effects that real imagery exhibits naturally. High fidelity also requires
hand-authored textures and materials.

Video diffusion models offer a different route. Trained on large
real-world video collections, they synthesize temporally coherent results with
realistic materials, lighting, shadows, and camera characteristics. Such
effects could thus emerge from learned priors rather than explicit
simulation in engines. Rendering and video generation, however, remain largely separate. Video
generators are controlled by text, images, or sparse structure and lack the
geometry and materials an engine provides. Engines, in turn, provide them but are
bound to their explicit appearance models. Generative
renderers~\citep{richter2021photorealism,cai2023generativerendering,liang2025diffusionrenderer,huang2026generative}
bridge the two: \emph{engine signals}, the inputs an engine exposes,
control \emph{what} is rendered, and a
learned prior determines \emph{how} it looks (Fig.~\ref{fig:teaser}).
Yet existing methods each accept only one kind of engine signal, and
most process whole videos
offline~\citep{liang2025diffusionrenderer,huang2026generative,gomez2026coarse,cohenbar2026realmaster,wei2026univideo,lin2026kiwi}
(Tab.~\ref{tab:related_scope}).

\begin{table}[t]
    \centering
    \scriptsize
    \setlength{\tabcolsep}{3pt}
    \renewcommand{\arraystretch}{1.05}
    \let\capNR\xmark
    \newcommand{\grp}[1]{\rowcolor{black!6}\multicolumn{5}{@{}l}{\textbf{\textit{#1}}}\\}
    \begin{tabularx}{\columnwidth}{@{}>{\raggedright\arraybackslash}Xcccc@{}}
        \toprule
        \rowcolor{s2rTableHeader}
        & \multicolumn{2}{c}{\textbf{Input}} & \multicolumn{2}{c@{}}{\textbf{Generation}} \\
        \rowcolor{s2rTableHeader}
        \textbf{Method} & \textbf{G-buffers} & \textbf{Engine render} & \textbf{Causal} & \textbf{Few-step} \\
        \midrule
        \grp{G-buffer renderers}
        DiffusionRenderer~\citep{liang2025diffusionrenderer} & \cmark & \capNR & \capNR & \capNR \\
        GWR~\citep{huang2026generative} & \cmark & \capNR & \capNR & \capNR \\
        NeuralSRender$^\dagger$~\citep{lu2026neuralsrender} & \cmark & \capNR & \capNR & \capNR \\
        RGBX-Next~\citep{zeng2026rgbx} & \cmark & \capNR & \cmark & \capNR \\
        AlayaRenderer-Flash~\citep{lin2026alayaflash} & \cmark & \capNR & \cmark & \cmark \\
        \midrule
        \grp{Engine-render translators}
        Coarse-to-Real~\citep{gomez2026coarse} & \capNR & \cmark & \capNR & \capNR \\
        C2R\#$^\dagger$~\citep{gomeznogales2026c2rsharp} & \capNR & \cmark & \capNR & \capNR \\
        RealMaster~\citep{cohenbar2026realmaster} & \capNR & \cmark & \capNR & \capNR \\
        \midrule
        \rowcolor{s2rTableMainOursRow}
        \textbf{\oursname{NeuRender} (ours)} & \cmark & \cmark & \cmark & \cmark \\
        \bottomrule
    \end{tabularx}
    \caption{\textbf{Capabilities of recent generative renderers.} Prior
    methods accept either G-buffers or engine renders, and most generate
    offline; NeuRender accepts both with one model and streams causally in
    few steps. Causal: each output depends only on current and past inputs;
    few-step: at most four sampling steps; $^\dagger$concurrent.}
    \label{tab:related_scope}
\end{table}

We take a step toward closing this gap with \textit{NeuRender}, a generative
renderer that turns engine signals into photorealistic video. It accepts
the two most common engine representations:
G-buffers~\citep{saito1990,zeng2024rgb,zeng2026rgbx}, which describe
geometry and materials as editable per-pixel maps, and the \emph{engine
render}~\citep{richter2021photorealism,gomez2026coarse,cohenbar2026realmaster},
its final output frame, for settings where internal buffers are
unavailable. NeuRender is \emph{streaming}: each block of output frames
depends only on the inputs received so far and on previously generated
frames (in the sense of streaming video generation, not asset or pixel streaming).

\begin{figure}[t]
    \centering
    \includegraphics[width=\linewidth]{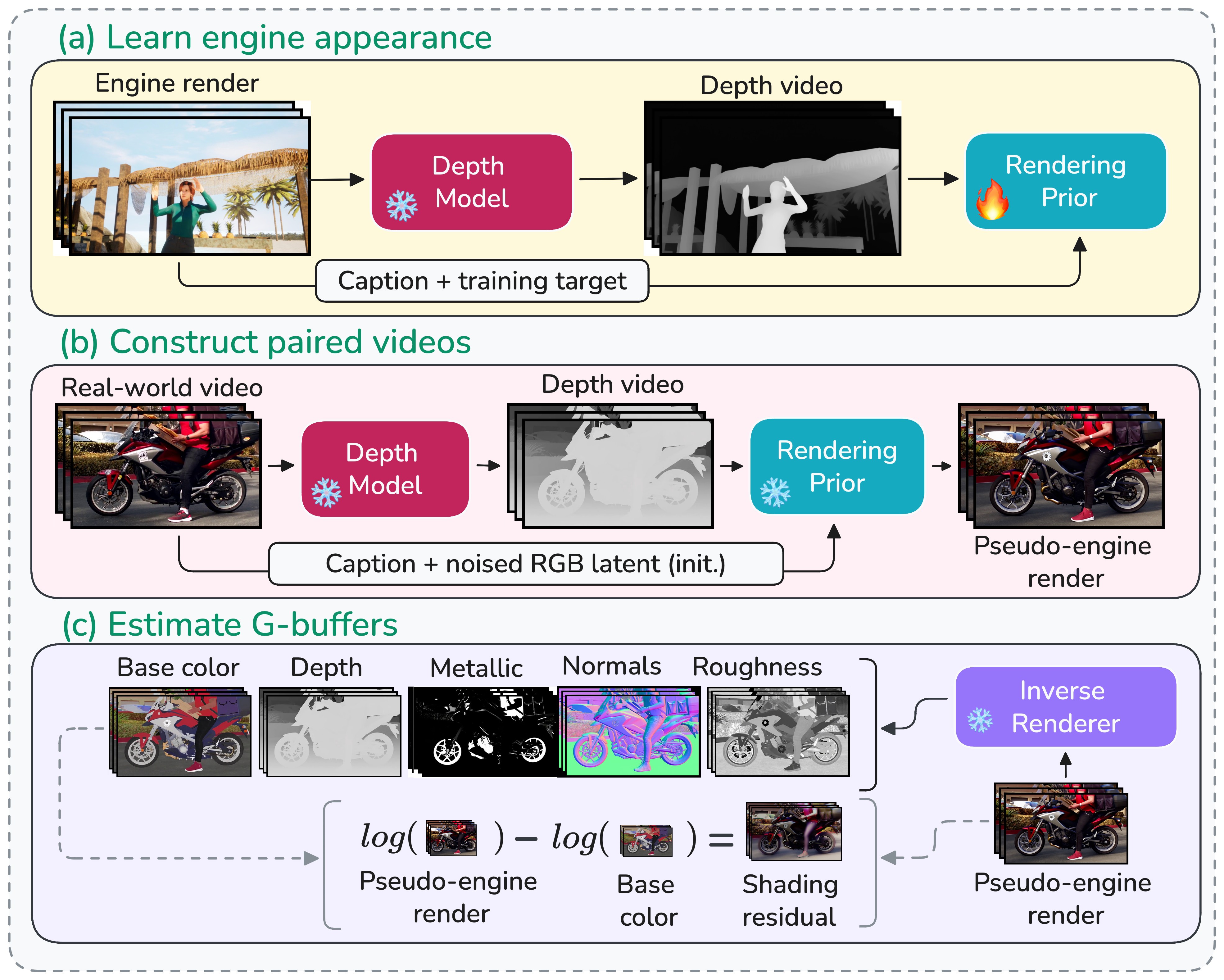}
    \caption{\textbf{Paired supervision from real videos.} (a)~A rendering
    prior learns engine appearance from Unreal Engine videos, given depth and a
    caption. (b)~From the noised real target video, it generates an aligned
    pseudo-engine render. (c)~An inverse renderer estimates five G-buffers, plus
    a shading residual (Eq.~\eqref{eq:shading_residual}).}
    \label{fig:data_generation_pipeline}
\end{figure}

Training such a generative renderer requires engine signals paired with real videos, which do not
exist at scale. We therefore invert the pairing: from each real-world
video we synthesize an aligned engine-style render, which we call a
\emph{pseudo-engine render}, estimate its G-buffers, and keep the original
video as the target
(Fig.~\ref{fig:data_generation_pipeline}). As G-buffers carry no
lighting information, and the engine render entangles it with synthetic appearance, we
add an optional \emph{shading residual}: the part of each frame that its
base color does not explain, which keeps illumination, shadows, and
highlights while largely discarding material appearance.

A single NeuRender model renders from full or partial G-buffers, with or
without the shading residual, or from engine renders, causally and in a few
steps. Since its training inputs are derived rather than native, we also
introduce \textit{NeuRender-Unreal}, a benchmark of native engine exports. On
NeuRender-Unreal and on three additional benchmarks of real, game, and synthetic
video, NeuRender balances realism and
fidelity better than recent methods, and joint training on both signal types is
more faithful than separate single-mode models.

Our contributions are:
\pagebreak[0]
\begin{samepage}
\begin{itemize}
    \item \textbf{NeuRender}, a single few-step streaming generative renderer that turns
    full or partial G-buffers or the engine render into photorealistic video.
    \item \textbf{An automatic data pipeline} that derives pseudo-engine renders, estimated
    G-buffers, and a shading residual from real videos, each kept as the target.
    \item \textbf{NeuRender-Unreal}, a benchmark of native engine exports with
    exact G-buffers, to evaluate NeuRender on native engine output.
    \item \textbf{An analysis of joint training}, which improves
    fidelity and geometric consistency over single-mode models.
\end{itemize}
\end{samepage}

\suppressfloats[t]

\section{Related Work}
\label{sec:related}

\paragraph{Generative rendering from engine signals.}
Deferred shading computes appearance from per-pixel geometry and material
buffers~\citep{deering1988,saito1990}, and neural rendering learns parts
of this pipeline~\citep{tewari2020state,thies2019deferred}. Early learned
renderers translated label maps into images and
videos~\citep{isola2017pix2pix,wang2018pix2pixhd,park2019spade,wang2018vid2vid},
predicted shading from screen-space buffers~\citep{Nalbach2016DeepSC}, or
enhanced engine renders~\citep{richter2021photorealism};
RGB$\leftrightarrow$X links synthesis with intrinsic
decomposition~\citep{zeng2024rgb}. Building on video diffusion
priors~\citep{ho2022videodiffusion,blattmann2023stablevideo,wan}, recent
methods render from G-buffers~\citep{liang2025diffusionrenderer,huang2026generative,lu2026neuralsrender} or from engine renders~\citep{gomez2026coarse,cohenbar2026realmaster,liu2026anygamerenderer}, including the concurrent NeuralSRender and AnyGameRenderer, and
V-RGBX~\citep{fang2026v} edits video through intrinsic properties.
Instruction-based video
editors~\citep{bai2026scaling,bai2026qwen,lin2026kiwi,wei2026univideo,decart2025lucyedit,xiao2026joyaivideoedit,wu2026loomvideo,tan2025omni,chen2026vino}
can also translate engine renders but are not trained on engine signals.
Each accepts one engine signal, and none streams from both
(Tab.~\ref{tab:related_scope}).

\paragraph{Unified and multi-condition models.}
Closest to ours, RGBX-Next~\citep{zeng2026rgbx} also streams realistic video
from G-buffers, but it cannot take the engine render and samples 20
undistilled steps with a fine-tuned Wan2.1-14B (about 400\,s per 17-frame
chunk on an A100). NeuRender instead renders from either engine signal with
one model, distilled to four causal steps on a 1.3B backbone. The concurrent
SolarRenderer~\citep{fang2026solarrenderer} adapts a frozen 33B backbone
with LoRAs to complete appearance missing from coarse structural videos,
whereas NeuRender follows dense engine signals and learns from real-video targets.
ControlNet~\citep{controlnet},
Cosmos-Transfer2.5~\citep{nvidia2025worldsimulation}, and
RenderFlow~\citep{zhang2026renderflow} add spatial controls such as edges
and depth, or G-buffers with rendered keyframes; NeuRender fuses either
engine signal through one patch embedding without extra tokens
(Sec.~\ref{sec:unified_conditioning}). RGBX-Next drops G-buffers at
sampling time and lights via irradiance buffers~\citep{zeng2026rgbx}, and RelightVid~\citep{fang2025relightvid}
and Light-A-Video~\citep{zhou2025lightavideo} relight videos; NeuRender
drops G-buffer inputs during training, accepts any subset, and lets the prompt set
the lighting without the shading residual.

\paragraph{Constructing paired supervision.}
Engines supply dense synthetic ground truth~\citep{richter2016playing,huang2026generative} but
no real-world counterpart. Unpaired translation
avoids paired targets~\citep{zhu2017cyclegan,hoffman2018cycada}, and
G-buffer methods estimate buffers from real videos by inverse
rendering~\citep{liang2025diffusionrenderer,lu2026neuralsrender,zeng2026rgbx}.
For engine renders, Coarse-to-Real~\citep{gomez2026coarse} uses synthetic coarse--fine
pairs, RealMaster~\citep{cohenbar2026realmaster} propagates anchor-frame
enhancements on engine renders, and, similar to our work, the concurrent
C2R\#~\citep{gomeznogales2026c2rsharp} learns a real-to-coarse mapping
that keeps real videos as targets. We instead derive a pseudo-engine render and its estimated G-buffers from each real video, which remains the target.

\paragraph{Streaming and few-step generation.}
Diffusion Forcing~\citep{chen2024diffusionforcing} samples per-token noise
levels, CausVid~\citep{causvid} makes bidirectional video diffusion
autoregressive, Self Forcing~\citep{selfforcing} trains on generated
history, FramePack~\citep{Zhang2025FrameCP} compresses context, and
distribution-matching distillation (DMD)~\citep{dmd,Yin2024ImprovedDM} reduces sampling
steps. Streaming video-to-video
methods~\citep{kodaira2023streamdiffusion,feng2026streamdiffusionv2,liang2025looking,hu2026streamingvideoeditingeasy,zhao2026sana,wang2026liveedit} take only RGB frames, while the
few-step AlayaRenderer-Flash~\citep{lin2026alayaflash} and
FrameDiffuser~\citep{beisswenger2025framediffuser} (one model per
environment) take only G-buffers. Like LiveEdit~\citep{wang2026liveedit}, NeuRender trains in stages
but yields one four-step causal model for both signals.

\begin{figure*}[t]
    \centering
    \includegraphics[width=0.92\linewidth]{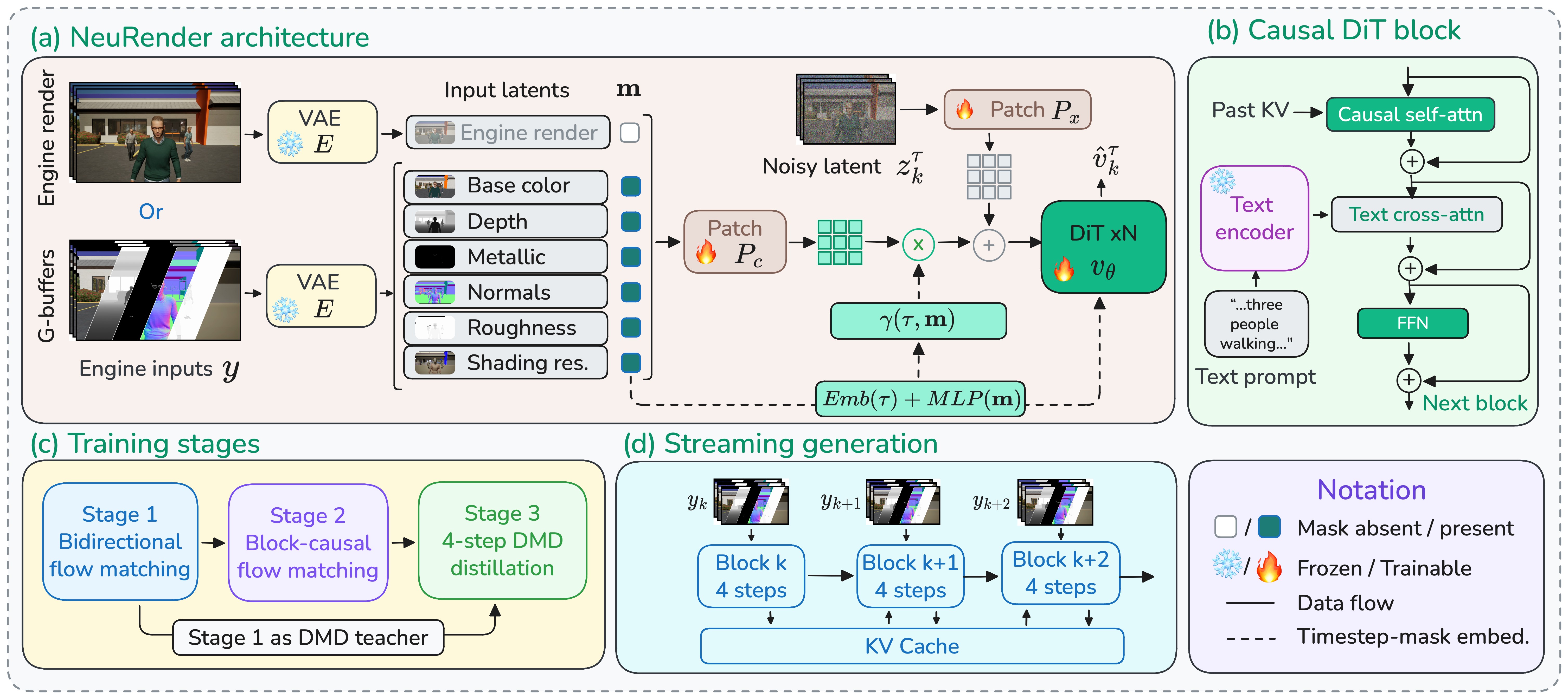}
    \caption{\textbf{NeuRender architecture.}
    (a)~VAE latents of all inputs are concatenated, with absent ones zeroed by the
    mask $\mathbf m$; a single patch embedding $P_c$, scaled by the gate
    $\gamma(\tau,\mathbf m)$, is added to the noisy-latent tokens, and the
    timestep--mask embedding modulates the DiT. (b)~Causal DiT block.
    (c)~Training stages (Stage~1: DMD teacher). (d)~Streaming: each
    block is denoised in four steps, then cached.}
    \label{fig:unified_conditioning}
\end{figure*}

\section{Method}
\label{sec:method}

Given a text prompt and full or partial G-buffers or an engine
render, NeuRender produces photorealistic video with a single diffusion
transformer
(Fig.~\ref{fig:unified_conditioning}). We build paired data from real
videos (Sec.~\ref{sec:data_construction}), condition on any mix of
engine signals (Sec.~\ref{sec:unified_conditioning}), and train
a streaming model (Sec.~\ref{sec:training_distillation}).

\subsection{Paired supervision from real videos}
\begin{table*}[tp]
    \centering
    \footnotesize
    \setlength{\tabcolsep}{2pt}
    \renewcommand{\arraystretch}{1.10}
    \colorlet{mainResultStripe}{black!2}
    \colorlet{mainResultSection}{black!5}
    \providecommand{\resultHeading}[2]{#1\,$#2$}
    \sisetup{detect-weight=true, mode=text, group-digits=false}
    \resizebox{\textwidth}{!}{%
    \begin{tabular}{@{}lcc*{16}{r}@{\hspace{6pt}}r@{}}
        \toprule
        \rowcolor{s2rBlue!9}
        \textbf{Method} & \textbf{Str.} & \shortstack{\textbf{Params}\\\textbf{(B)}} &
        \multicolumn{6}{c}{\textbf{NeuRender-Real}} &
        \multicolumn{3}{c}{\textbf{NeuRender-Unreal}} &
        \multicolumn{3}{c}{\textbf{SAIL-VOS}} &
        \multicolumn{3}{c}{\textbf{OmniWorld}} &
        \shortstack{\textbf{Avg.}\\\textbf{(4 sets)}} &
        \textbf{FPS} \\
        \cmidrule(lr){4-9}\cmidrule(lr){10-12}\cmidrule(lr){13-15}\cmidrule(lr){16-18}\cmidrule(lr){19-19}\cmidrule(l){20-20}
        & & & Real.\,$\uparrow$ & Fid.\,$\uparrow$ & GT\,$\uparrow$ & MAE\,$\downarrow$ & FID\,$\downarrow$ & FVD\,$\downarrow$ &
        Real.\,$\uparrow$ & Fid.\,$\uparrow$ & MAE\,$\downarrow$ &
        Real.\,$\uparrow$ & Fid.\,$\uparrow$ & MAE\,$\downarrow$ &
        Real.\,$\uparrow$ & Fid.\,$\uparrow$ & MAE\,$\downarrow$ & $\uparrow$ & $\uparrow$ \\
        \addlinespace[3pt]
        \rowcolor{mainResultSection}
        \multicolumn{20}{@{}l}{\textbf{G-buffer input}} \\
        RGB$\leftrightarrow$X~\citep{zeng2024rgb} &  & 0.87 & \tablenum[table-format=1.2]{2.14} & \tablenum[table-format=1.2]{3.40} & \tablenum[table-format=1.2]{2.89} & \tablenum[table-format=1.4]{0.0599} & \tablenum[table-format=3.1]{76.5} & \tablenum[table-format=4.1]{748.4} & \tablenum[table-format=1.2]{1.91} & \tablenum[table-format=1.2]{3.60} & \tablenum[table-format=1.4]{0.0222} & \tablenum[table-format=1.2]{1.93} & \tablenum[table-format=1.2]{3.52} & \tablenum[table-format=1.4]{0.0520} & \tablenum[table-format=1.2]{2.26} & \tablenum[table-format=1.2]{3.33} & \tablenum[table-format=1.4]{0.0315} & \cellcolor{s2rBlue!16}\tablenum[table-format=1.2]{2.67} & \tablenum[table-format=2.2]{0.75} \\
        \rowcolor{mainResultStripe}
        DiffusionRenderer~\citep{liang2025diffusionrenderer} &  & 1.5 & \tablenum[table-format=1.2]{2.30} & \tablenum[table-format=1.2]{3.61} & \tablenum[table-format=1.2]{2.96} & \tablenum[table-format=1.4]{0.0376} & \tablenum[table-format=3.1]{94.9} & \tablenum[table-format=4.1]{379.2} & \tablenum[table-format=1.2]{1.85} & \tablenum[table-format=1.2]{3.78} & \tablenum[table-format=1.4]{0.0156} & \tablenum[table-format=1.2]{2.04} & \tablenum[table-format=1.2]{3.62} & \tablenum[table-format=1.4]{0.0272} & \tablenum[table-format=1.2]{2.36} & \tablenum[table-format=1.2]{3.38} & \tablenum[table-format=1.4]{0.0221} & \cellcolor{s2rBlue!16}\tablenum[table-format=1.2]{2.77} & \tablenum[table-format=2.2]{0.60} \\
        FrameDiffuser~\citep{beisswenger2025framediffuser} &  & 0.86 & \tablenum[table-format=1.2]{1.64} & \tablenum[table-format=1.2]{2.36} & \tablenum[table-format=1.2]{2.54} & \tablenum[table-format=1.4]{0.0982} & \tablenum[table-format=3.1]{112.0} & \tablenum[table-format=4.1]{910.2} & \tablenum[table-format=1.2]{1.60} & \tablenum[table-format=1.2]{2.57} & \tablenum[table-format=1.4]{0.0400} & \tablenum[table-format=1.2]{1.57} & \tablenum[table-format=1.2]{2.59} & \tablenum[table-format=1.4]{0.0538} & \tablenum[table-format=1.2]{1.70} & \tablenum[table-format=1.2]{2.19} & \tablenum[table-format=1.4]{0.0514} & \cellcolor{s2rBlue!16}\tablenum[table-format=1.2]{1.99} & \tablenum[table-format=2.2]{0.92} \\
        \rowcolor{mainResultStripe}
        GWR~\citep{huang2026generative} &  & 1.4 & \tablenum[table-format=1.2]{2.89} & \tablenum[table-format=1.2]{3.01} & \tablenum[table-format=1.2]{2.84} & \tablenum[table-format=1.4]{0.0520} & \tablenum[table-format=3.1]{87.8} & \tablenum[table-format=4.1]{619.6} & \tablenum[table-format=1.2]{2.06} & \tablenum[table-format=1.2]{2.69} & \tablenum[table-format=1.4]{0.0261} & \tablenum[table-format=1.2]{2.45} & \tablenum[table-format=1.2]{3.03} & \tablenum[table-format=1.4]{0.0829} & \tablenum[table-format=1.2]{2.52} & \tablenum[table-format=1.2]{2.97} & \tablenum[table-format=1.4]{0.0346} & \cellcolor{s2rBlue!16}\tablenum[table-format=1.2]{2.69} & \tablenum[table-format=2.2]{3.24} \\
        NeuralSRender~\citep{lu2026neuralsrender} &  & 5 & \tablenum[table-format=1.2]{3.68} & \tablenum[table-format=1.2]{3.38} & \tablenum[table-format=1.2]{2.98} & \tablenum[table-format=1.4]{0.0643} & \tablenum[table-format=3.1]{76.2} & \tablenum[table-format=4.1]{530.1} & \tablenum[table-format=1.2]{2.70} & \tablenum[table-format=1.2]{3.27} & \tablenum[table-format=1.4]{0.0388} & \streamsecond{3.33} & \tablenum[table-format=1.2]{3.54} & \tablenum[table-format=1.4]{0.0398} & \tablenum[table-format=1.2]{2.87} & \tablenum[table-format=1.2]{3.24} & \tablenum[table-format=1.4]{0.0345} & \cellcolor{s2rBlue!16}\streamsecond{3.25} & \tablenum[table-format=2.2]{7.94} \\
        \rowcolor{mainResultStripe}
        AlayaRenderer-Flash~\citep{lin2026alayaflash} & \ding{51} & 1.57 & \tablenum[table-format=1.2]{2.26} & \tablenum[table-format=1.2]{3.07} & \tablenum[table-format=1.2]{2.75} & \tablenum[table-format=1.4]{0.0569} & \tablenum[table-format=3.1]{99.7} & \tablenum[table-format=4.1]{871.6} & \tablenum[table-format=1.2]{1.85} & \tablenum[table-format=1.2]{3.07} & \tablenum[table-format=1.4]{0.0258} & \tablenum[table-format=1.2]{2.03} & \tablenum[table-format=1.2]{3.23} & \tablenum[table-format=1.4]{0.0381} & \tablenum[table-format=1.2]{2.18} & \tablenum[table-format=1.2]{2.89} & \tablenum[table-format=1.4]{0.0296} & \cellcolor{s2rBlue!16}\tablenum[table-format=1.2]{2.52} & \streamsecond{27.96} \\
        \specialrule{0.35pt}{2pt}{1pt}
        \rowcolor{s2rOursPale}
        \oursname{NeuRender} (w/o shading) & \ding{51} & 1.4 & \ourmetric{\streambest{3.84}} & \ourmetric{\streamsecond{3.74}} & \ourmetric{\streamsecond{3.47}} & \ourmetric{\streamsecond{0.0345}} & \ourmetric{\hphantom{0}\streamsecond{63.1}} & \ourmetric{\hphantom{0}\streamsecond{374.1}} & \ourmetric{\streambest{3.36}} & \ourmetric{\streamsecond{3.67}} & \ourmetric{\streamsecond{0.0183}} & \ourmetric{\streambest{3.47}} & \ourmetric{\streamsecond{3.71}} & \ourmetric{\streamsecond{0.0312}} & \ourmetric{\streambest{3.03}} & \ourmetric{\streamsecond{3.58}} & \ourmetric{\streamsecond{0.0223}} & \cellcolor{s2rOursPale}\ourmetric{\streambest{3.55}} & \ourmetric{\streambest{30.58}} \\
        \rowcolor{s2rOursPale}
        \oursname{NeuRender} (w/ shading) & \ding{51} & 1.4 & \ourmetric{\streamsecond{3.77}} & \ourmetric{\streambest{3.96}} & \ourmetric{\streambest{3.65}} & \ourmetric{\streambest{0.0280}} & \ourmetric{\hphantom{0}\streambest{51.3}} & \ourmetric{\hphantom{0}\streambest{291.1}} & \ourmetric{\streamsecond{3.20}} & \ourmetric{\streambest{3.68}} & \ourmetric{\streambest{0.0162}} & \ourmetric{\tablenum[table-format=1.2]{3.29}} & \ourmetric{\streambest{3.82}} & \ourmetric{\streambest{0.0260}} & \ourmetric{\streamsecond{2.99}} & \ourmetric{\streambest{3.76}} & \ourmetric{\streambest{0.0193}} & \cellcolor{s2rOursPale}\ourmetric{\streambest{3.55}} & \ourmetric{\streambest{30.58}} \\
        \midrule
        \rowcolor{mainResultSection}
        \multicolumn{20}{@{}l}{\textbf{Engine-render input}} \\
        OmniVideo~\citep{tan2025omni} &  & 1.4 & \tablenum[table-format=1.2]{3.06} & \tablenum[table-format=1.2]{3.39} & \tablenum[table-format=1.2]{3.04} & \tablenum[table-format=1.4]{0.1075} & \tablenum[table-format=3.1]{61.2} & \tablenum[table-format=4.1]{331.5} & \tablenum[table-format=1.2]{2.40} & \tablenum[table-format=1.2]{2.36} & \tablenum[table-format=1.4]{0.0994} & \tablenum[table-format=1.2]{2.42} & \tablenum[table-format=1.2]{2.70} & \tablenum[table-format=1.4]{0.1315} & \tablenum[table-format=1.2]{2.75} & \tablenum[table-format=1.2]{2.87} & \tablenum[table-format=1.4]{0.0643} & \cellcolor{s2rBlue!16}\tablenum[table-format=1.2]{2.74} & \tablenum[table-format=2.2]{2.30} \\
        \rowcolor{mainResultStripe}
        Lucy Edit~\citep{decart2025lucyedit} &  & 5 & \tablenum[table-format=1.2]{3.00} & \tablenum[table-format=1.2]{3.95} & \tablenum[table-format=1.2]{3.29} & \tablenum[table-format=1.4]{0.0295} & \tablenum[table-format=3.1]{60.6} & \tablenum[table-format=4.1]{322.3} & \tablenum[table-format=1.2]{2.25} & \tablenum[table-format=1.2]{3.58} & \streamsecond{0.0157} & \tablenum[table-format=1.2]{2.34} & \tablenum[table-format=1.2]{3.77} & \streambest{0.0229} & \tablenum[table-format=1.2]{2.61} & \tablenum[table-format=1.2]{3.00} & \streamsecond{0.0206} & \cellcolor{s2rBlue!16}\tablenum[table-format=1.2]{3.01} & \tablenum[table-format=2.2]{5.45} \\
        UniVideo~\citep{wei2026univideo} &  & 13 & \tablenum[table-format=1.2]{2.85} & \tablenum[table-format=1.2]{4.06} & \tablenum[table-format=1.2]{3.25} & \tablenum[table-format=1.4]{0.0568} & \tablenum[table-format=3.1]{65.1} & \tablenum[table-format=4.1]{445.1} & \tablenum[table-format=1.2]{2.02} & \streambest{4.05} & \tablenum[table-format=1.4]{0.0369} & \tablenum[table-format=1.2]{2.29} & \tablenum[table-format=1.2]{3.54} & \tablenum[table-format=1.4]{0.0795} & \tablenum[table-format=1.2]{2.45} & \streambest{3.88} & \tablenum[table-format=1.4]{0.0296} & \cellcolor{s2rBlue!16}\tablenum[table-format=1.2]{3.05} & \tablenum[table-format=2.2]{0.21} \\
        \rowcolor{mainResultStripe}
        Editto~\citep{bai2026scaling} &  & 14 & \tablenum[table-format=1.2]{3.62} & \tablenum[table-format=1.2]{3.99} & \streamsecond{3.51} & \tablenum[table-format=1.4]{0.0373} & \tablenum[table-format=3.1]{58.4} & \tablenum[table-format=4.1]{351.8} & \tablenum[table-format=1.2]{2.68} & \tablenum[table-format=1.2]{3.64} & \tablenum[table-format=1.4]{0.0221} & \streamsecond{3.41} & \tablenum[table-format=1.2]{3.68} & \tablenum[table-format=1.4]{0.0425} & \tablenum[table-format=1.2]{2.84} & \tablenum[table-format=1.2]{3.52} & \tablenum[table-format=1.4]{0.0282} & \cellcolor{s2rBlue!16}\tablenum[table-format=1.2]{3.41} & \tablenum[table-format=2.2]{0.50} \\
        Qwen+VACE~\citep{wu2025qwenimagetechnicalreport,vace} &  & 1.4 & \tablenum[table-format=1.2]{3.49} & \tablenum[table-format=1.2]{3.42} & \tablenum[table-format=1.2]{3.19} & \tablenum[table-format=1.4]{0.0534} & \tablenum[table-format=3.1]{67.8} & \tablenum[table-format=4.1]{452.9} & \tablenum[table-format=1.2]{2.09} & \tablenum[table-format=1.2]{2.60} & \tablenum[table-format=1.4]{0.0290} & \tablenum[table-format=1.2]{2.86} & \tablenum[table-format=1.2]{3.16} & \tablenum[table-format=1.4]{0.0463} & \tablenum[table-format=1.2]{2.45} & \tablenum[table-format=1.2]{2.93} & \tablenum[table-format=1.4]{0.0382} & \cellcolor{s2rBlue!16}\tablenum[table-format=1.2]{2.87} & \tablenum[table-format=2.2]{1.85} \\
        \rowcolor{mainResultStripe}
        Qwen+VACE~\citep{wu2025qwenimagetechnicalreport,vace} &  & 14 & \tablenum[table-format=1.2]{3.47} & \tablenum[table-format=1.2]{3.91} & \tablenum[table-format=1.2]{3.45} & \tablenum[table-format=1.4]{0.0299} & \tablenum[table-format=3.1]{59.6} & \tablenum[table-format=4.1]{357.6} & \tablenum[table-format=1.2]{2.31} & \tablenum[table-format=1.2]{2.99} & \tablenum[table-format=1.4]{0.0226} & \tablenum[table-format=1.2]{2.65} & \tablenum[table-format=1.2]{3.58} & \tablenum[table-format=1.4]{0.0295} & \tablenum[table-format=1.2]{2.80} & \tablenum[table-format=1.2]{3.49} & \tablenum[table-format=1.4]{0.0250} & \cellcolor{s2rBlue!16}\tablenum[table-format=1.2]{3.13} & \tablenum[table-format=2.2]{0.13} \\
        VInO~\citep{chen2026vino} &  & 13 & \tablenum[table-format=1.2]{3.60} & \tablenum[table-format=1.2]{1.25} & \tablenum[table-format=1.2]{1.33} & \tablenum[table-format=1.4]{0.2430} & \tablenum[table-format=3.1]{106.9} & \tablenum[table-format=4.1]{795.6} & \tablenum[table-format=1.2]{2.67} & \tablenum[table-format=1.2]{1.42} & \tablenum[table-format=1.4]{0.1486} & \tablenum[table-format=1.2]{2.71} & \tablenum[table-format=1.2]{1.31} & \tablenum[table-format=1.4]{0.2507} & \tablenum[table-format=1.2]{2.69} & \tablenum[table-format=1.2]{1.21} & \tablenum[table-format=1.4]{0.1300} & \cellcolor{s2rBlue!16}\tablenum[table-format=1.2]{1.94} & \tablenum[table-format=2.2]{0.11} \\
        \rowcolor{mainResultStripe}
        Coarse-to-Real~\citep{gomez2026coarse} &  & 14 & \streamsecond{3.69} & \tablenum[table-format=1.2]{3.76} & \tablenum[table-format=1.2]{3.26} & \tablenum[table-format=1.4]{0.0373} & \tablenum[table-format=3.1]{67.7} & \tablenum[table-format=4.1]{397.9} & \streamsecond{2.95} & \tablenum[table-format=1.2]{3.70} & \tablenum[table-format=1.4]{0.0192} & \streambest{3.65} & \tablenum[table-format=1.2]{3.66} & \tablenum[table-format=1.4]{0.0431} & \streambest{3.31} & \tablenum[table-format=1.2]{3.80} & \tablenum[table-format=1.4]{0.0264} & \cellcolor{s2rBlue!16}\streamsecond{3.56} & \tablenum[table-format=2.2]{0.12} \\
        Kiwi Edit~\citep{lin2026kiwi} &  & 5 & \tablenum[table-format=1.2]{3.43} & \streambest{4.30} & \tablenum[table-format=1.2]{3.43} & \streamsecond{0.0288} & \hphantom{0}\streamsecond{57.3} & \tablenum[table-format=4.1]{282.2} & \tablenum[table-format=1.2]{2.33} & \tablenum[table-format=1.2]{3.84} & \tablenum[table-format=1.4]{0.0275} & \tablenum[table-format=1.2]{2.58} & \streambest{3.88} & \tablenum[table-format=1.4]{0.0253} & \tablenum[table-format=1.2]{2.92} & \tablenum[table-format=1.2]{3.67} & \tablenum[table-format=1.4]{0.0328} & \cellcolor{s2rBlue!16}\tablenum[table-format=1.2]{3.32} & \tablenum[table-format=2.2]{5.73} \\
        \rowcolor{mainResultStripe}
        LoomVideo~\citep{wu2026loomvideo} &  & 5 & \tablenum[table-format=1.2]{3.41} & \tablenum[table-format=1.2]{3.65} & \tablenum[table-format=1.2]{3.22} & \tablenum[table-format=1.4]{0.0476} & \tablenum[table-format=3.1]{64.3} & \tablenum[table-format=4.1]{471.1} & \tablenum[table-format=1.2]{2.66} & \tablenum[table-format=1.2]{2.93} & \tablenum[table-format=1.4]{0.0547} & \tablenum[table-format=1.2]{2.96} & \tablenum[table-format=1.2]{3.19} & \tablenum[table-format=1.4]{0.0572} & \tablenum[table-format=1.2]{2.63} & \tablenum[table-format=1.2]{3.39} & \tablenum[table-format=1.4]{0.0351} & \cellcolor{s2rBlue!16}\tablenum[table-format=1.2]{3.09} & \tablenum[table-format=2.2]{3.90} \\
        Qwen-VEdit~\citep{bai2026qwen} &  & 20 & \tablenum[table-format=1.2]{3.10} & \tablenum[table-format=1.2]{3.26} & \tablenum[table-format=1.2]{3.00} & \tablenum[table-format=1.4]{0.0498} & \tablenum[table-format=3.1]{73.7} & \tablenum[table-format=4.1]{678.9} & \tablenum[table-format=1.2]{2.47} & \tablenum[table-format=1.2]{2.65} & \tablenum[table-format=1.4]{0.0346} & \tablenum[table-format=1.2]{2.50} & \tablenum[table-format=1.2]{2.68} & \tablenum[table-format=1.4]{0.0561} & \tablenum[table-format=1.2]{2.55} & \tablenum[table-format=1.2]{2.79} & \tablenum[table-format=1.4]{0.0374} & \cellcolor{s2rBlue!16}\tablenum[table-format=1.2]{2.75} & \tablenum[table-format=2.2]{0.22} \\
        \rowcolor{mainResultStripe}
        StreamDiffusion (SD-Turbo)~\citep{kodaira2023streamdiffusion} & \ding{51} & 0.87 & \tablenum[table-format=1.2]{2.43} & \tablenum[table-format=1.2]{1.53} & \tablenum[table-format=1.2]{1.67} & \tablenum[table-format=1.4]{0.1283} & \tablenum[table-format=3.1]{73.4} & \tablenum[table-format=4.1]{1018.8} & \tablenum[table-format=1.2]{2.00} & \tablenum[table-format=1.2]{0.78} & \tablenum[table-format=1.4]{0.1126} & \tablenum[table-format=1.2]{2.16} & \tablenum[table-format=1.2]{1.30} & \tablenum[table-format=1.4]{0.1355} & \tablenum[table-format=1.2]{2.45} & \tablenum[table-format=1.2]{1.05} & \tablenum[table-format=1.4]{0.0788} & \cellcolor{s2rBlue!16}\tablenum[table-format=1.2]{1.62} & \streamsecond{37.40} \\
        StreamV2V~\citep{liang2025looking} & \ding{51} & 0.86 & \tablenum[table-format=1.2]{2.34} & \tablenum[table-format=1.2]{2.24} & \tablenum[table-format=1.2]{2.30} & \tablenum[table-format=1.4]{0.0762} & \tablenum[table-format=3.1]{66.3} & \tablenum[table-format=4.1]{846.4} & \tablenum[table-format=1.2]{1.90} & \tablenum[table-format=1.2]{1.90} & \tablenum[table-format=1.4]{0.0536} & \tablenum[table-format=1.2]{2.01} & \tablenum[table-format=1.2]{2.14} & \tablenum[table-format=1.4]{0.0676} & \tablenum[table-format=1.2]{2.33} & \tablenum[table-format=1.2]{1.60} & \tablenum[table-format=1.4]{0.0607} & \cellcolor{s2rBlue!16}\tablenum[table-format=1.2]{2.05} & \tablenum[table-format=2.2]{10.94} \\
        \rowcolor{mainResultStripe}
        StreamDiffusionV2~\citep{feng2026streamdiffusionv2} & \ding{51} & 1.4 & \tablenum[table-format=1.2]{3.44} & \tablenum[table-format=1.2]{2.90} & \tablenum[table-format=1.2]{2.73} & \tablenum[table-format=1.4]{0.0739} & \tablenum[table-format=3.1]{85.2} & \tablenum[table-format=4.1]{664.1} & \tablenum[table-format=1.2]{2.53} & \tablenum[table-format=1.2]{2.40} & \tablenum[table-format=1.4]{0.0329} & \tablenum[table-format=1.2]{2.92} & \tablenum[table-format=1.2]{2.72} & \tablenum[table-format=1.4]{0.0652} & \tablenum[table-format=1.2]{2.59} & \tablenum[table-format=1.2]{2.27} & \tablenum[table-format=1.4]{0.0464} & \cellcolor{s2rBlue!16}\tablenum[table-format=1.2]{2.72} & \tablenum[table-format=2.2]{29.97} \\
        SANA-Stream~\citep{zhao2026sana} & \ding{51} & 2.3 & \tablenum[table-format=1.2]{2.96} & \tablenum[table-format=1.2]{3.73} & \tablenum[table-format=1.2]{3.33} & \tablenum[table-format=1.4]{0.0612} & \tablenum[table-format=3.1]{59.2} & \tablenum[table-format=4.1]{326.4} & \tablenum[table-format=1.2]{2.31} & \tablenum[table-format=1.2]{3.47} & \tablenum[table-format=1.4]{0.0324} & \tablenum[table-format=1.2]{2.21} & \tablenum[table-format=1.2]{3.26} & \tablenum[table-format=1.4]{0.0573} & \tablenum[table-format=1.2]{2.49} & \tablenum[table-format=1.2]{3.59} & \tablenum[table-format=1.4]{0.0274} & \cellcolor{s2rBlue!16}\tablenum[table-format=1.2]{2.96} & \streambest{77.42} \\
        \rowcolor{mainResultStripe}
        LiveEdit~\citep{wang2026liveedit} & \ding{51} & 1.4 & \tablenum[table-format=1.2]{3.29} & \tablenum[table-format=1.2]{3.10} & \tablenum[table-format=1.2]{2.91} & \tablenum[table-format=1.4]{0.0454} & \tablenum[table-format=3.1]{84.9} & \tablenum[table-format=4.1]{662.2} & \tablenum[table-format=1.2]{2.37} & \tablenum[table-format=1.2]{2.94} & \tablenum[table-format=1.4]{0.0201} & \tablenum[table-format=1.2]{2.84} & \tablenum[table-format=1.2]{2.97} & \tablenum[table-format=1.4]{0.0459} & \tablenum[table-format=1.2]{2.39} & \tablenum[table-format=1.2]{2.33} & \tablenum[table-format=1.4]{0.0407} & \cellcolor{s2rBlue!16}\tablenum[table-format=1.2]{2.77} & \tablenum[table-format=2.2]{30.58} \\
        JoyAI-Edit~\citep{xiao2026joyaivideoedit} & \ding{51} & 16 & \tablenum[table-format=1.2]{2.70} & \streamsecond{4.21} & \tablenum[table-format=1.2]{3.45} & \tablenum[table-format=1.4]{0.0319} & \tablenum[table-format=3.1]{59.4} & \hphantom{0}\streambest{258.0} & \tablenum[table-format=1.2]{2.20} & \tablenum[table-format=1.2]{3.86} & \tablenum[table-format=1.4]{0.0200} & \tablenum[table-format=1.2]{2.29} & \streamsecond{3.87} & \tablenum[table-format=1.4]{0.0305} & \tablenum[table-format=1.2]{2.58} & \streamsecond{3.86} & \tablenum[table-format=1.4]{0.0232} & \cellcolor{s2rBlue!16}\tablenum[table-format=1.2]{3.10} & \tablenum[table-format=2.2]{19.56} \\
        \rowcolor{mainResultStripe}
        SVEET~\citep{hu2026streamingvideoeditingeasy} & \ding{51} & 1.4 & \tablenum[table-format=1.2]{2.98} & \tablenum[table-format=1.2]{3.59} & \tablenum[table-format=1.2]{3.17} & \tablenum[table-format=1.4]{0.0427} & \tablenum[table-format=3.1]{80.1} & \tablenum[table-format=4.1]{872.2} & \tablenum[table-format=1.2]{2.15} & \tablenum[table-format=1.2]{3.64} & \tablenum[table-format=1.4]{0.0183} & \tablenum[table-format=1.2]{2.18} & \tablenum[table-format=1.2]{3.58} & \tablenum[table-format=1.4]{0.0363} & \tablenum[table-format=1.2]{2.20} & \tablenum[table-format=1.2]{3.51} & \tablenum[table-format=1.4]{0.0303} & \cellcolor{s2rBlue!16}\tablenum[table-format=1.2]{2.91} & \tablenum[table-format=2.2]{15.00} \\
        \specialrule{0.35pt}{2pt}{1pt}
        \rowcolor{s2rOursPale}
        \oursname{NeuRender} & \ding{51} & 1.4 & \ourmetric{\streambest{3.70}} & \ourmetric{\tablenum[table-format=1.2]{4.10}} & \ourmetric{\streambest{3.67}} & \ourmetric{\streambest{0.0235}} & \ourmetric{\hphantom{0}\streambest{45.6}} & \ourmetric{\hphantom{0}\streamsecond{278.0}} & \ourmetric{\streambest{3.20}} & \ourmetric{\streamsecond{3.94}} & \ourmetric{\streambest{0.0136}} & \ourmetric{\tablenum[table-format=1.2]{3.28}} & \ourmetric{\tablenum[table-format=1.2]{3.86}} & \ourmetric{\streamsecond{0.0240}} & \ourmetric{\streamsecond{3.01}} & \ourmetric{\tablenum[table-format=1.2]{3.71}} & \ourmetric{\streambest{0.0179}} & \cellcolor{s2rOursPale}\ourmetric{\streambest{3.59}} & \ourmetric{\tablenum[table-format=2.2]{30.58}} \\
        \bottomrule
    \end{tabular}%
    }
    \caption{\textbf{Comparison with existing methods.} NeuRender has the best Avg.\ with
    engine renders and, from G-buffers, the best among G-buffer methods (0.01 below
    Coarse-to-Real), while streaming with one DiT. \ding{51}: streaming. Avg.: mean over
    datasets of unrounded $\sqrt{\mathrm{Real.}\,\mathrm{Fid.}}$; GT, FID, FVD: NeuRender-Real
    only. Bold underline/underline: best/second per input group. Params exclude text
    encoders, VAEs, and auxiliary control networks; FPS: H100 denoiser frames/s. DiffusionRenderer uses 24 frames.}
    \label{tab:main_results}\label{tab:people200_main}\label{tab:unirender_real_main}
\end{table*}

\label{sec:data_construction}

Each real video, kept as the target, yields engine signals
(Fig.~\ref{fig:data_generation_pipeline}): the tuple $(c,g,p,x)$ holds a pseudo-engine render $c$, estimated
G-buffers $g$ (base color, depth, metallic, surface normals, roughness), a caption $p$, and the real video $x$.

\paragraph{Pseudo-engine renders.}
To produce $c$, we learn a depth-conditioned video
prior $F_\psi$ for engine-rendered appearance by fine-tuning
Wan2.1-VACE-14B~\citep{vace} with LoRA on MultiCam~\citep{bai2025recammaster} videos rendered with
Unreal Engine~5, conditioned on depth $d_s$ estimated by
DepthCrafter~\citep{hu2025-DepthCrafter} and a
Qwen2.5-VL~\citep{qwen25vl2025} caption $p_s$, with the rendered video $c_s$ as the target
(Fig.~\ref{fig:data_generation_pipeline}a). Depth is estimated
equally well from real and rendered videos and carries geometry but not
appearance, so $F_\psi$ renders any depth video in engine style.
Depth is thus a shared signal across domains: $F_\psi$ learns real-to-engine
translation from engine videos alone, without paired real and engine footage.

For a real video $r$ from Ditto-1M~\citep{bai2026scaling} with estimated
depth $d_r$ and caption $p$, we then generate
\begin{equation}
    c=F_\psi(d_r,p;E(r)),\qquad x=r,
\end{equation}
where $E$ is the video-VAE encoder and the semicolon denotes initialization
from a noised encoding of $r$ (Fig.~\ref{fig:data_generation_pipeline}b).
Depth fixes layout and motion, and the initialization preserves local
structure that depth misses (object boundaries, textures), keeping $c$ aligned with $x$. As $c$ plays the role of the engine's final output frame, we refer to pseudo-engine and native engine renders alike as \emph{engine renders}.

\paragraph{G-buffers and shading.}
\label{sec:shading_residual}
The pretrained per-pixel inverse renderer of Generative World
Renderer~\citep{huang2026generative}, applied to $c$, yields $g=(g^1,\ldots,g^5)$: base color, depth, metallic, surface
normals, and roughness. These maps carry no lighting, whereas $c$ entangles
lighting with synthetic material appearance. Following the intrinsic-image
model~\citep{barrow1978recovering} (frame $\approx$ base color $\times$ shading), we separate the two
with an RGB shading residual, the log ratio of each frame to its base color:
\begin{equation}
    h_{\mathrm{raw}}
    =\log(c_{\mathrm{lin}}+\delta)
    -\log(g^1_{\mathrm{lin}}+\delta),
    \label{eq:shading_residual}
\end{equation}
where $c_{\mathrm{lin}}$ and $g^1_{\mathrm{lin}}$ are linear-RGB versions of
$c$ and $g^1$, and $\delta>0$ stabilizes near-zero values. This log ratio approximates log shading, \ie, illumination, cast shadows,
and occlusion, and also absorbs effects the multiplicative model omits:
specular highlights, tone mapping, and base-color errors. With a native
engine, it uses the engine render and exported base color. Spatial filtering and sigmoid encoding produce the bounded input
$h$, which we append to $g$ as an auxiliary input
(Fig.~\ref{fig:data_generation_pipeline}c). As $g$ and $h$ are derived from $c$, both modes describe the same scene and share $x$. A VLM judge~\citep{zheng2023judging,chen2024mllm} screens pairs for rendered appearance, scene and
motion fidelity, temporal consistency, and artifacts, leaving 50K curated pairs.

\paragraph{NeuRender-Unreal benchmark.}
To also obtain native engine signals, we capture NeuRender-Unreal in
Unreal Engine~5.8, sampling one of 50 characters,
one of 30 locations across five scenes, one of five camera trajectories,
and one of two focal lengths (18 and 30\,mm), yielding 206 videos rendered at $1920\times1080$ and 15\,fps. Each frame is exported as the final post-processed engine render with
aligned depth, base color, metallic, roughness, and normals without
post-processing, \ie, exact rather than estimated G-buffers.

\begin{figure*}[!tp]
    \centering
    \includegraphics[width=0.94\linewidth]{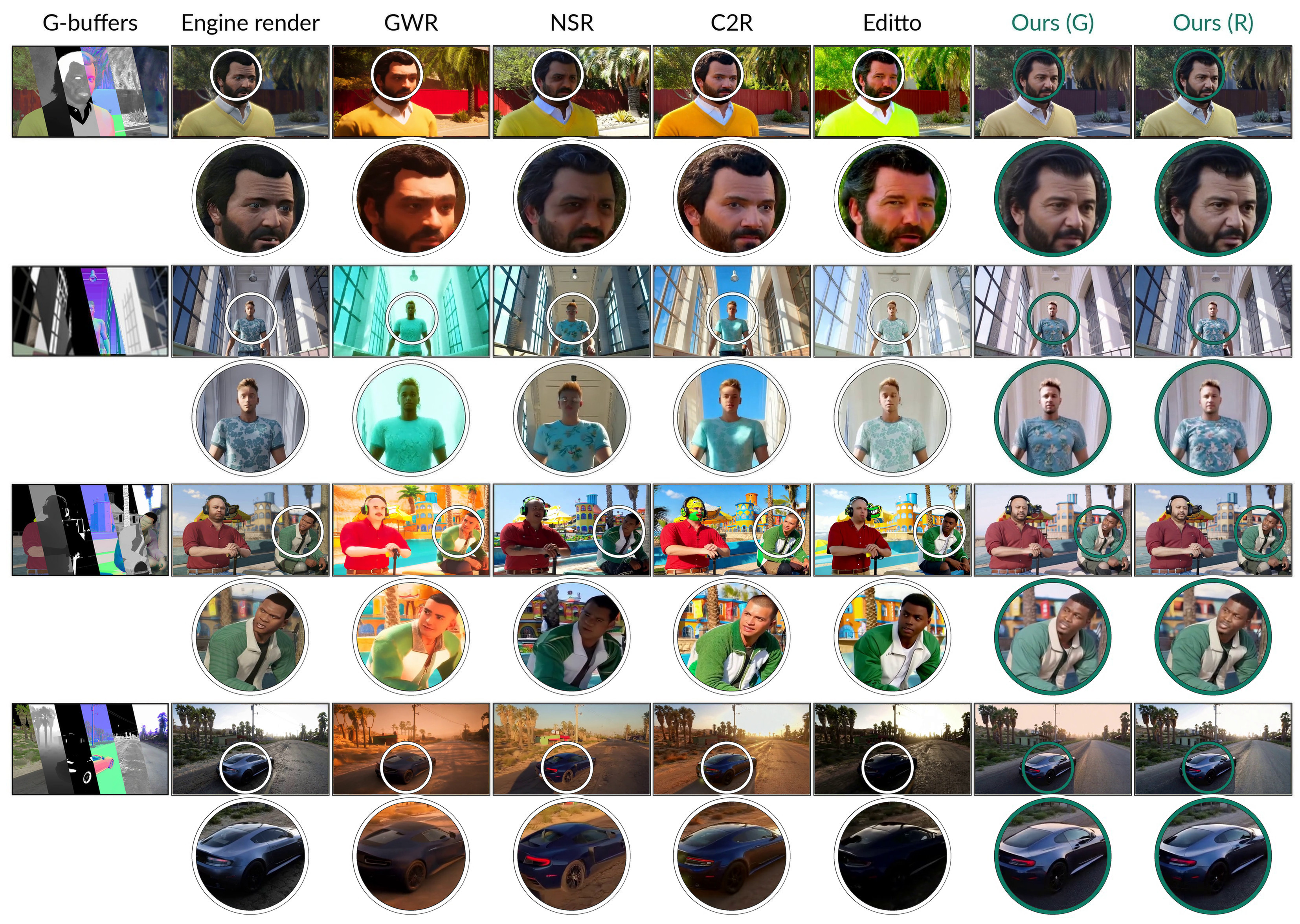}
    \vspace{-4pt}
    \caption{\textbf{Qualitative comparison.} Baselines alter the scene's lighting or
    content; NeuRender preserves both in either mode. Rows: SAIL-VOS,
    NeuRender-Unreal, SAIL-VOS, and OmniWorld; teal insets: NeuRender.
    NSR: NeuralSRender; C2R: Coarse-to-Real; Ours
    (G)/(R): from G-buffers/engine renders.}
    \label{fig:qualitative_comparison}
\end{figure*}

\subsection{Conditioning on engine signals}
\label{sec:problem_formulation}
\label{sec:unified_conditioning}

\paragraph{Input layout and encoding.}
NeuRender generates a $T$-frame video $\hat x_{1:T}$ from engine signals
and a text prompt $p$ describing the scene, with parameters $\theta$ shared across modes, using one input layout
\begin{equation}
    u=(c,g^1,\ldots,g^5,h),
    \label{eq:input_interfaces}
\end{equation}
so $u_1=c$, $u_{2:6}=g$, and $u_7=h$. A binary availability mask
$\mathbf m\in\{0,1\}^7$ marks the supplied inputs: the \emph{engine-render mode} sets $\mathbf m=(1,0,\ldots,0)$, and the
\emph{G-buffer mode} marks the supplied G-buffers and, optionally, $h$.
NeuRender builds on the diffusion transformer (DiT), video VAE, and text
encoder of Wan~\citep{wan}. Each supplied input is encoded by $E$, and the seven latents form one condition
latent
\begin{equation}
    y=\operatorname{concat}_{i=1}^{7}\!\bigl(m_iE(u_i)\bigr),
    \label{eq:condition_packing}
\end{equation}
where $\operatorname{concat}$ stacks latents along the channel dimension in
the order of Eq.~\eqref{eq:input_interfaces}. Masking after encoding zeroes
absent latents but keeps their channels, so every input combination has the same shape. A single patch embedding
$P_c$ maps $y$ to the token grid of the video patch embedding $P_x$.

\paragraph{Gated additive fusion.}
For streaming, the target latent $z=E(x)$ and $y$ are split into aligned
temporal blocks $z_k$ and $y_k$, $k=1,\ldots,K$. At noise level
$\tau\in[0,1]$ (clean to noise), the noisy block
$z_k^\tau$ and its condition are fused as
\begin{equation}
    f_k^\tau
    =P_x(z_k^\tau)+\gamma(\tau,\mathbf m)P_c(y_k),
    \label{eq:unified_input_fusion}
\end{equation}
where $\gamma(\tau,\mathbf m)=\sigma(g(e_\tau+e_{\mathbf m}))\in(0,1)$ is a learned scalar gate with sigmoid $\sigma$. Zeroed
latents do not reveal which inputs are missing, and the right
conditioning strength depends on them, so an MLP embedding $e_{\mathbf m}$
is added to the timestep embedding $e_\tau$; a small MLP $g$ maps this joint
embedding to the gate logit at every denoising step, and the same embedding
modulates the DiT blocks and output head. As $m_1=1$ only for the engine
render, $\mathbf m$ also identifies the mode, so no mode flag is needed, and
additive fusion keeps the token count unchanged.
From fused tokens, text, and temporal context, the DiT $v_\theta$ predicts
the velocity $\hat v_k^\tau$.

\subsection{Joint training and streaming generation}
\label{sec:training_distillation}

\paragraph{Input sampling and buffer dropout.}
Each tuple can supervise either mode and any nonempty G-buffer subset; at each iteration, every example draws a mask: engine render only, all five
G-buffers with the shading residual, a single one of these six signals, or a
random partial subset. We call incomplete G-buffer cases buffer dropout; all
stages use this distribution.

\paragraph{Training stages and streaming inference.}
Training follows the three stages of LiveEdit~\citep{wang2026liveedit}
(Fig.~\ref{fig:unified_conditioning}c). Stage~1 learns conditional
generation with bidirectional attention over the whole video. Stages~1 and~2 optimize
conditional flow matching~\citep{lipman2023flow,liu2023rectified}, as in Wan: with Gaussian noise
$\epsilon_k\sim\mathcal N(0,I)$, we minimize
\begin{equation}
    \begin{aligned}
        z_k^\tau&=(1-\tau)z_k+\tau\epsilon_k,\\
        v_k^\star&=\epsilon_k-z_k,\\
        \mathcal L_{\mathrm{FM}}
            &=\mathbb E_{x,\mathbf m,k,\tau,\epsilon_k}\!\left[w(\tau)
              \bigl\lVert\hat v_k^\tau-v_k^\star\bigr\rVert_2^2\right],
    \end{aligned}
    \label{eq:flow_training}
\end{equation}
where $\hat v_k^\tau$ is predicted from Eq.~\eqref{eq:unified_input_fusion}
and $w(\tau)$ is a weight.

Stage~2 fine-tunes the model for autoregressive rollout: attention is
restricted to the current and preceding latent blocks, and, as in
Diffusion Forcing~\citep{chen2024diffusionforcing,causvid}, noise levels are
sampled independently per block and shared within it.
Stage~3 distills the Stage~2 generator to four steps per block with
distribution-matching distillation~\citep{dmd,Yin2024ImprovedDM} on
autoregressive rollouts of the generator's own outputs, as in Self
Forcing~\citep{selfforcing}: a frozen
Stage~1 score model represents the data, a trainable copy models generated
samples, and the difference of their conditional scores, under the same
inputs and masks, supplies the generator gradient.
\label{sec:causal_rollout}
At inference, the distilled renderer $R_\theta$ generates each latent block in four
denoising steps from the conditions and generated history:
\begin{equation}
    \hat z_k
    =R_\theta\bigl(y_{\leq k},\hat z_{<k},p,\mathbf m;\xi_k\bigr),
    \label{eq:causal_rendering}
\end{equation}
where $\xi_k$ is the initial noise
(Fig.~\ref{fig:unified_conditioning}d); earlier conditions and outputs
enter through the KV cache. After each block, a clean-context pass
updates the KV cache, and the VAE decodes the streamed latents into
frames $\hat x_{1:T}$.

\makeatletter
\let\ftype@table\ftype@figure
\makeatother
\setcounter{topnumber}{2}
\setcounter{totalnumber}{3}
\setcounter{dbltopnumber}{2}
\renewcommand\topfraction{0.92}
\renewcommand\dbltopfraction{0.92}
\renewcommand\textfraction{0.08}

\section{Experiments}
\label{sec:experiments}

\subsection{Experimental setup}
\label{sec:evaluation_protocol}

\paragraph{Implementation details.}
NeuRender is initialized from Wan2.1-T2V-1.3B~\citep{wan}, with the VAE
and text encoder frozen, and trained on
the 50K pairs (Sec.~\ref{sec:data_construction}) as 41-frame
$832\times480$ videos with AdamW, batch size four, and BF16 on four H100 GPUs:
45K iterations each for Stages~1 and~2, then 4K for distillation.
Stages~2 and~3 use one latent frame per block; at inference, NeuRender
generates three latent frames per block (better than one;
Tab.~\ref{tab:ablation_nfpb}) with four
denoising steps and a rolling KV cache.
We
evaluate on NeuRender-Real (200 held-out real videos with pseudo-engine-render inputs), NeuRender-Unreal (206 videos of native engine exports),
SAIL-VOS~\citep{hu2019sailvos} (95), and OmniWorld~\citep{zhou2025omniworld}
(144); the latter three are compared with their engine renders. We
evaluate the first 41 frames at 15 FPS.

\paragraph{Baselines and metrics.}
Tab.~\ref{tab:main_results} compares NeuRender with the G-buffer
renderers RGB$\leftrightarrow$X~\citep{zeng2024rgb},
DiffusionRenderer~\citep{liang2025diffusionrenderer},
FrameDiffuser~\citep{beisswenger2025framediffuser},
GWR~\citep{huang2026generative}, NeuralSRender~\citep{lu2026neuralsrender},
and the streaming AlayaRenderer-Flash~\citep{lin2026alayaflash}; and, for
engine renders, Coarse-to-Real~\citep{gomez2026coarse}, offline video
editors, a Qwen+VACE
pipeline~\citep{wu2025qwenimagetechnicalreport,vace}, and streaming video-to-video methods. Each
receives the inputs it supports. Ratings from a Qwen3.8-27B VLM judge~\cite{yang2025qwen3,ki2026state} (0--5) assess
output-only realism (Real.), fidelity to the engine render (Fid.), agreement with the
real-video target (GT), and, in ablations, temporal consistency (Temp.).
Aligned depth MAE measures geometry preservation, and FID and FVD compare
outputs with real videos on NeuRender-Real. The overall score (Avg.)
averages $\sqrt{\mathrm{Real.}\,\mathrm{Fid.}}$ over datasets.

\subsection{Comparison with existing methods}
\label{sec:main_results}

\begin{figure}[!tbp]
    \centering
    \includegraphics[width=0.9\columnwidth]{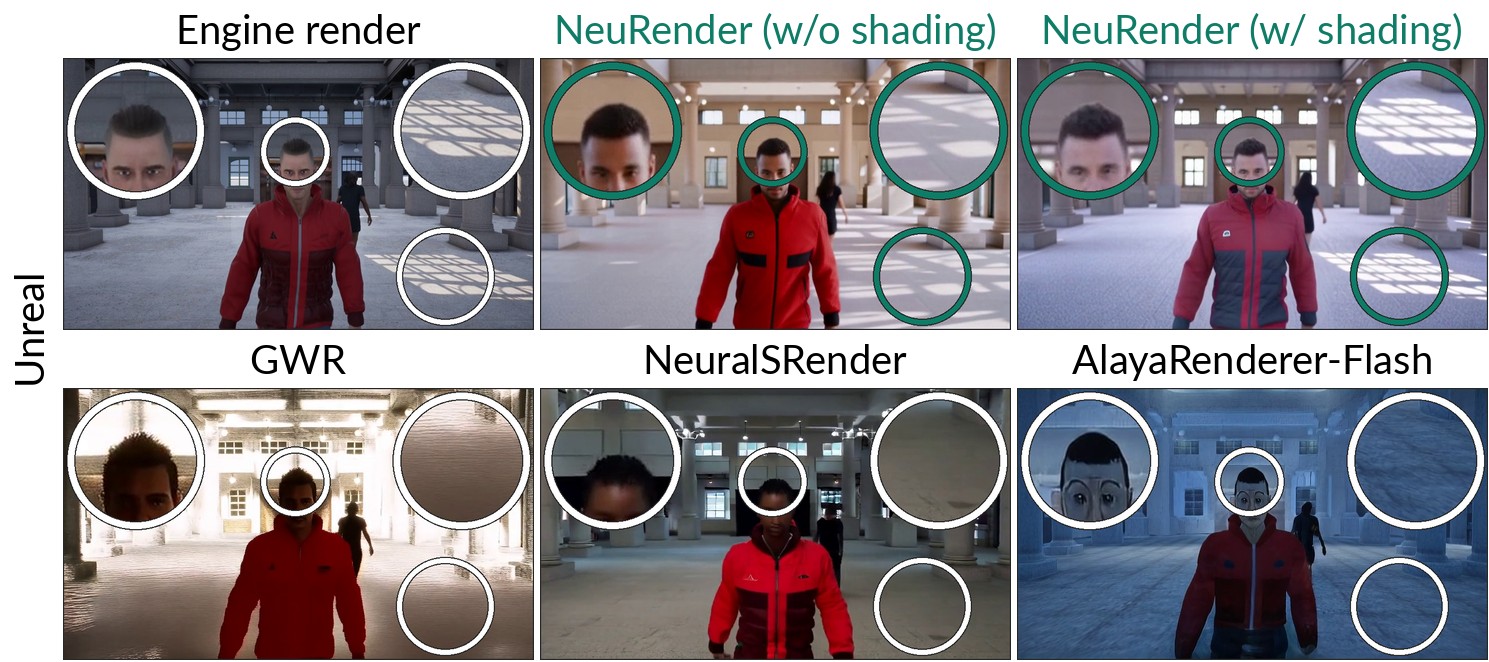}
    \caption{\textbf{Rendering from G-buffers} (NeuRender-Unreal). NeuRender
    keeps layout and identity and, with the shading residual, the engine's
    light pattern; baselines shift lighting or alter faces.}
    \label{fig:gbuffer_main}
\end{figure}

\paragraph{G-buffer rendering.}
From G-buffers, NeuRender has the highest fidelity and lowest depth MAE
among ranked G-buffer methods on every dataset, and on NeuRender-Real also the
highest realism and lowest FID and FVD (Tab.~\ref{tab:main_results}, Fig.~\ref{fig:qualitative_comparison}).
As the shading residual derives from the engine render, we
withhold it at inference, which still outperforms GWR and
NeuralSRender in realism, fidelity, and depth MAE on all four datasets
(overall 3.55 versus 3.25), with the highest streaming realism on
each (Fig.~\ref{fig:gbuffer_main}).

\begin{table}[!tbp]
    \centering
    \mainAblationStyle
    \fontsize{6.8}{8}\selectfont
    \setlength{\tabcolsep}{1.1pt}
    \renewcommand{\arraystretch}{1.04}
    \begin{tabular*}{\columnwidth}{@{\extracolsep{\fill}}l*{8}{r}@{}}
        \toprule
        & \multicolumn{4}{c}{\textbf{G-buffers}} & \multicolumn{4}{c}{\textbf{Engine render}} \\
        \cmidrule(lr){2-5}\cmidrule(l){6-9}
        \textbf{Setup} & R$\uparrow$ & F$\uparrow$ & D$\downarrow$ & T$\uparrow$
        & R$\uparrow$ & F$\uparrow$ & D$\downarrow$ & T$\uparrow$ \\
        \midrule
        Stage 1 (bidirectional) & \mainAblationScore{3.209836037302} & \mainAblationScore{3.634609054424} & \mainAblationDepth{0.025416061789} & \mainAblationScore{3.566987133084} & \mainAblationScore{3.129236494351} & \mainAblationScore{3.734379916307} & \mainAblationDepth{0.022922157589} & \mainAblationScore{3.554470277636} \\
        Stage 2 (causal) & \mainAblationScore{3.006062993244} & \mainAblationScore{3.530892899319} & \mainAblationDepth{0.027827601552} & \mainAblationScore{3.287185033782} & \mainAblationScore{2.968990887413} & \mainAblationScore{3.551782266735} & \mainAblationDepth{0.027513734384} & \mainAblationScore{3.272619123659} \\
        1 latent frame/block & \mainAblationScore{3.254504421450} & \mainAblationScore{3.680178534676} & \mainAblationDepth{0.026541347358} & \mainAblationScore{3.512915105320} & \mainAblationScore{3.117439781695} & \mainAblationScore{3.789503011883} & \mainAblationDepth{0.024060410304} & \mainAblationScore{3.473113431840} \\
        Separate specialists & \ablationBest{\mainAblationScore{3.360745606938}} & \mainAblationScore{3.756172623817} & \mainAblationDepth{0.037245887743} & \mainAblationScore{3.627215089706} & \mainAblationScore{3.122226288821} & \mainAblationScore{3.697060535446} & \mainAblationDepth{0.043587980993} & \mainAblationScore{3.483084759836} \\
        Channel concat. & \mainAblationScore{3.323064384262} & \mainAblationScore{3.646984678217} & \mainAblationDepth{0.025552792324} & \mainAblationScore{3.647211541191} & \mainAblationScore{3.032069302504} & \mainAblationScore{3.329348314026} & \mainAblationDepth{0.029774582011} & \mainAblationScore{3.529026571283} \\
        \midrule
        \rowcolor{s2rOursPale}
        \oursname{NeuRender} & \mainAblationScore{3.312562922273} & \ablationBest{\mainAblationScore{3.805359384865}} & \ablationBest{\mainAblationDepth{0.022368139816}} & \ablationBest{\mainAblationScore{3.648098173224}} & \ablationBest{\mainAblationScore{3.296198042639}} & \ablationBest{\mainAblationScore{3.903844642935}} & \ablationBest{\mainAblationDepth{0.019720806137}} & \ablationBest{\mainAblationScore{3.568641912224}} \\
        \bottomrule
    \end{tabular*}
    \caption{\textbf{Ablations} (mean over four datasets). Distillation, three-latent-frame
    blocks, and joint training improve nearly every metric. R/F/T: Qwen
    realism/fidelity/temporal; D: depth MAE; bold underline: best per mode.}
    \label{tab:ablation_design_generation}\label{tab:specialist_ablation}
    \label{tab:generation_configurations}\label{tab:ablation_streaming}\label{tab:ablation_nfpb}
\end{table}

\paragraph{Engine-render translation.}
From engine renders, NeuRender obtains the best overall score (3.59), the
highest GT rating, and the lowest FID on NeuRender-Real (45.6 versus 57.3
for Kiwi Edit), with the lowest depth MAE on three datasets (Lucy Edit is
lower on SAIL-VOS). Fidelity and realism trade off: editors that largely preserve the
rendered input (Kiwi Edit, UniVideo, JoyAI-Edit) match or exceed our fidelity
on some datasets but keep its synthetic look, trailing by 0.5--0.9 in mean realism,
whereas VInO gains realism by altering the scene (Fid.\ 1.21--1.42). Some baselines
also lead in realism on SAIL-VOS and OmniWorld, but none matches the overall
score. Across modes, G-buffers give slightly
higher realism on three datasets, and engine renders give lower depth MAE on all
four. On NeuRender-Unreal, both modes\label{sec:unreal_evaluation} obtain the highest realism among all
methods, demonstrating that training on estimated inputs transfers to native
engine exports (Fig.~\ref{fig:qualitative_comparison}).

\begin{figure}[t]
    \centering
    \includegraphics[width=0.9\linewidth]{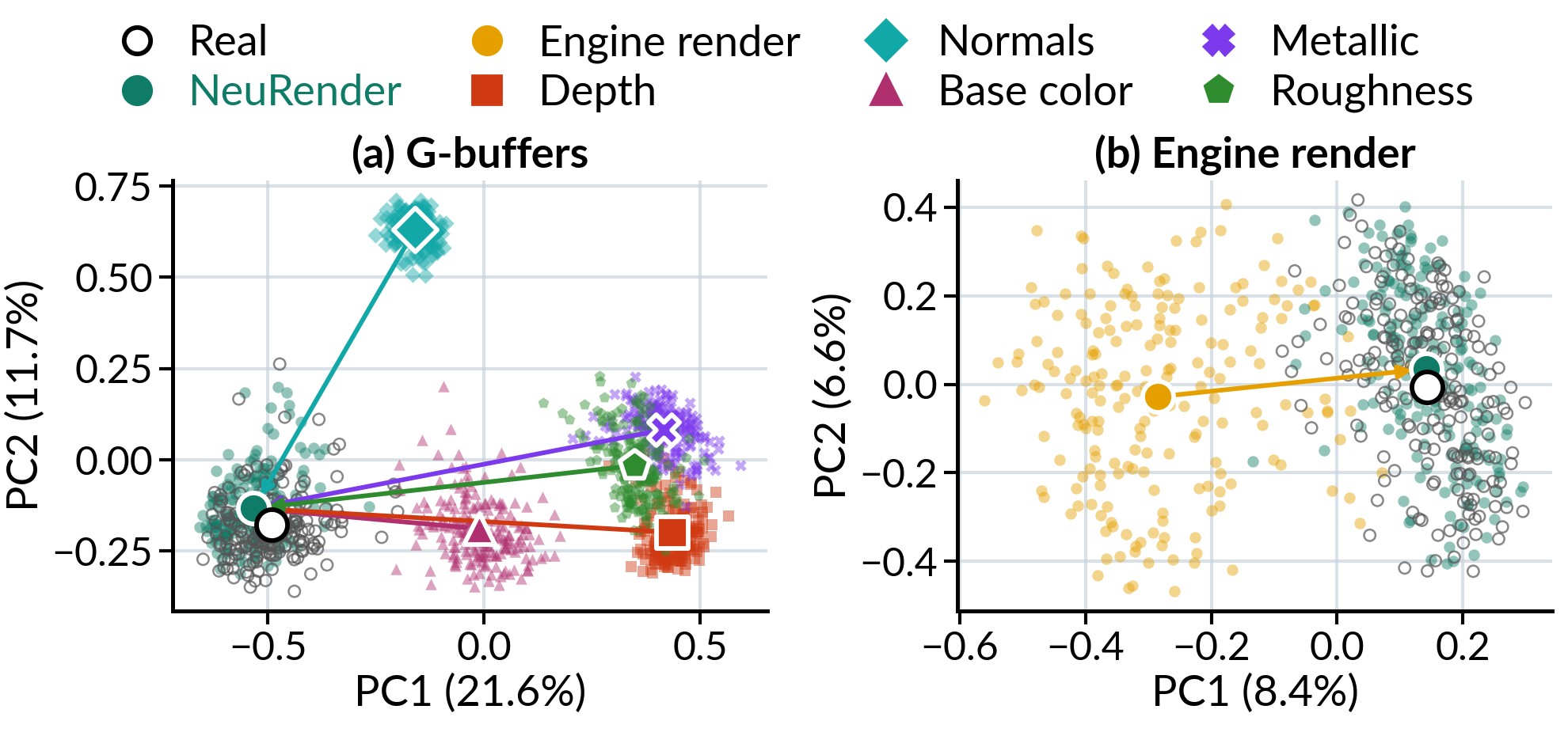}\\[3pt]
    \includegraphics[width=0.9\columnwidth]{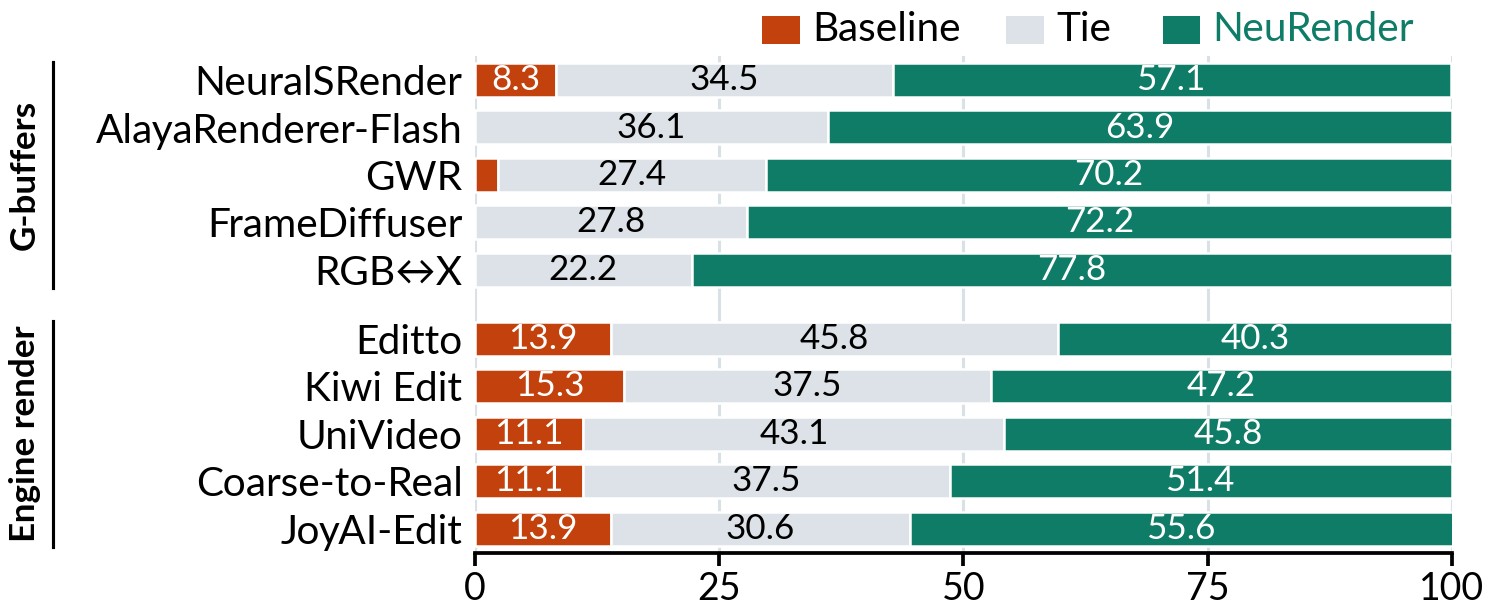}
    \caption{\textbf{Appearance and human preferences.} Top: PCA of CSD-L
    descriptors on NeuRender-Real (200 videos) for inputs (left: G-buffers,
    right: engine renders), NeuRender outputs, and real targets; arrows link
    input to output centroids. Bottom: raters prefer NeuRender over every
    baseline (pairwise \%, averaged over realism, layout, and temporal
    stability).}
    \label{fig:csd_appearance_space}\label{fig:user_study}
\end{figure}

\paragraph{Qualitative and temporal comparison.}
Baselines mainly alter illumination and content
(Fig.~\ref{fig:qualitative_comparison}). GWR, which must infer the
lighting, warms the garden, tints the hall cyan, and casts a sunset
over the desert road; Coarse-to-Real also warms the garden and the road, adds
blue sky, and paints over a face; NeuralSRender oversaturates the beachfront and
repaints the roadside house; Editto darkens the road; and all four alter the
identity of the seated man. NeuRender receives the
engine's lighting in both modes (via the shading residual from G-buffers)
and keeps it, the people's identities, and the layout while replacing the synthetic appearance. Among streaming methods, it
has the highest physical-plausibility sub-score of the realism rating on all three rated datasets, and users
prefer it over every baseline in both modes (Fig.~\ref{fig:user_study};
\eg, 70.2\% versus 2.4\% against GWR), and their ranking of baselines
tracks Avg.\ in Tab.~\ref{tab:main_results} (Spearman $\rho=0.76$).
In CSD~\citep{somepalli2024measuring} style-descriptor space, NeuRender outputs in both modes largely
overlap the real targets, while engine renders and G-buffers lie
apart (Fig.~\ref{fig:csd_appearance_space}), so a style descriptor
independent of the VLM judge also places our outputs near real videos.

\subsection{Ablation studies}
\label{sec:planned_ablations}

Compared with two separately trained 1.3B specialists
(Tab.~\ref{tab:specialist_ablation}), joint training keeps G-buffer realism
comparable (3.31 versus 3.36), improves G-buffer fidelity, temporal
consistency, and depth MAE (0.022 versus 0.037), and improves all four
engine-render metrics, at the same training budget.
Engine renders carry appearance cues and G-buffers carry clean geometry and
material structure; training on both maps them to a shared
representation, so each mode benefits from the other, and one model serves any engine
output, from RGB alone to full G-buffers.
Across training stages, causal
fine-tuning (Stage~2) worsens every metric relative to Stage~1
(Tab.~\ref{tab:ablation_design_generation}), and
distillation more than recovers the loss: the four-step model exceeds both
multi-step stages on all metrics in both modes. Although Stages~2 and~3
train with one latent frame per block, generating three per block at
inference is better on all mean metrics.
For conditioning, concatenating the
G-buffer latents with the noisy latent along channels, trained on the same
50K pairs, matches NeuRender's realism and temporal consistency but lowers
fidelity (3.65 versus 3.81) and raises depth MAE (0.026 versus 0.022).
Buffer dropout also removes reliance on any single buffer.

\subsection{Partial inputs and lighting control}
\label{sec:illumination_editing}

\begin{figure}[!tbp]
    \centering
    \includegraphics[width=1.0\columnwidth]{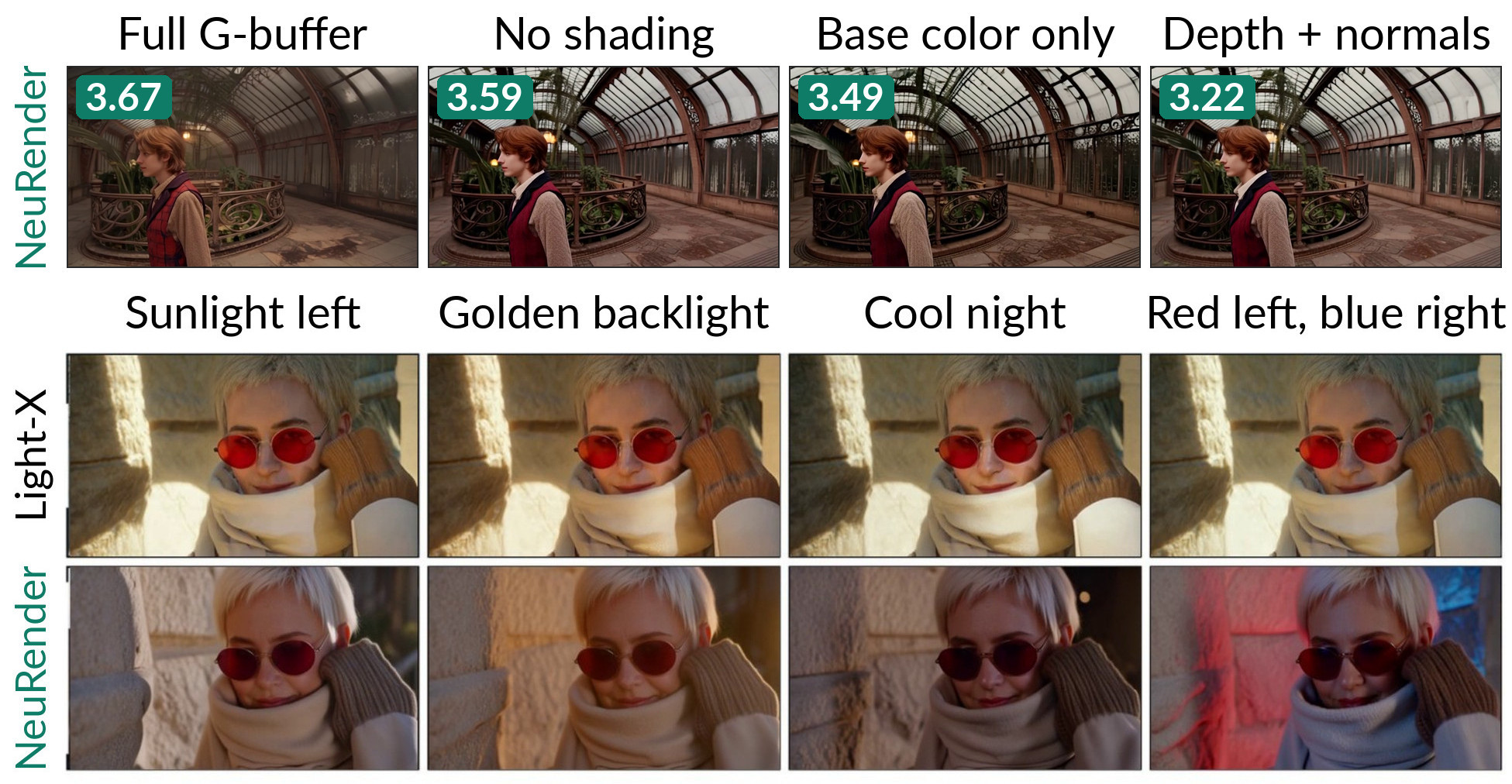}
    \caption{\textbf{Partial inputs and lighting control.} Top: NeuRender with
    progressively fewer G-buffers (mean Qwen realism and fidelity). Bottom:
    without the shading residual, a prompt sets the lighting; NeuRender follows
    it and keeps the subject and wall, while Light-X~\citep{liu2025lightx}
    (engine renders, same prompt) barely changes the scene's lighting.}
    \label{fig:local_basecolor_edit}
\end{figure}

Unlike an engine render, G-buffers can be withheld individually; with
buffer dropout, NeuRender renders from any subset
(Fig.~\ref{fig:local_basecolor_edit}, top). Against a matched no-dropout
model on NeuRender-Real, SAIL-VOS, and OmniWorld, it scores similarly with full
G-buffers, but the gap widens as inputs are removed.
Withholding the shading residual also lets the prompt set the lighting with
the other G-buffers fixed. NeuRender follows lighting prompts more closely
than Light-A-Video~\citep{zhou2025lightavideo}, Light-X~\citep{liu2025lightx},
and UniLumos~\citep{liu2025unilumos} given engine renders
(Fig.~\ref{fig:local_basecolor_edit}).

\section{Discussion and Conclusion}
\label{sec:discussion}

\begin{figure}[!tbp]
    \centering
    \includegraphics[width=1.0\columnwidth]{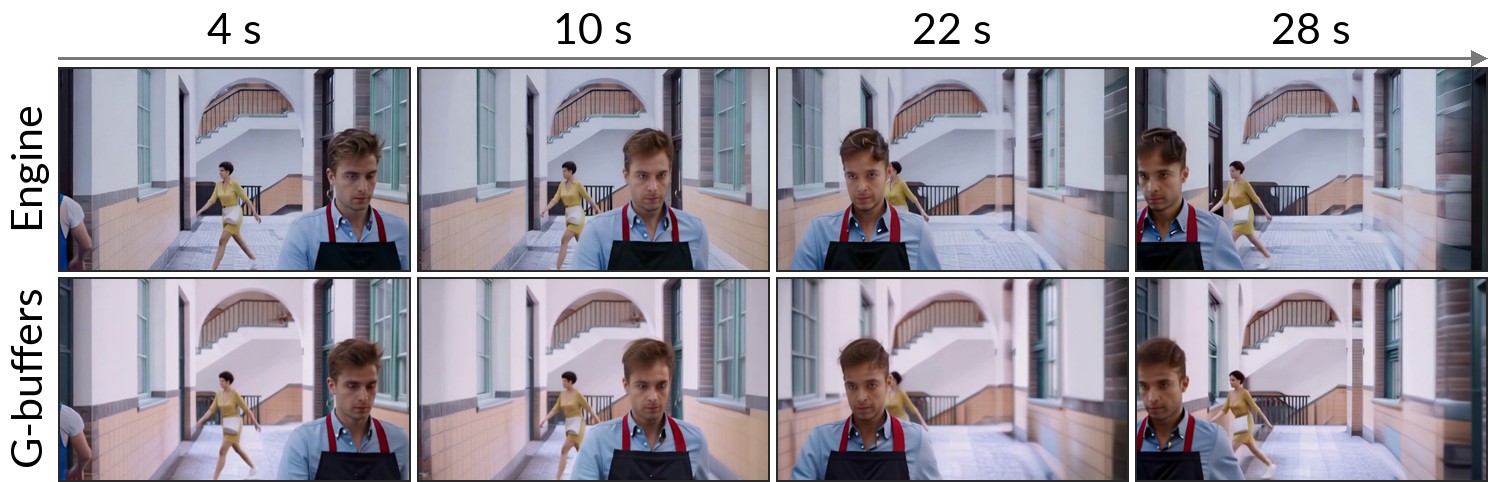}\\[3pt]
    \includegraphics[width=1.0\columnwidth]{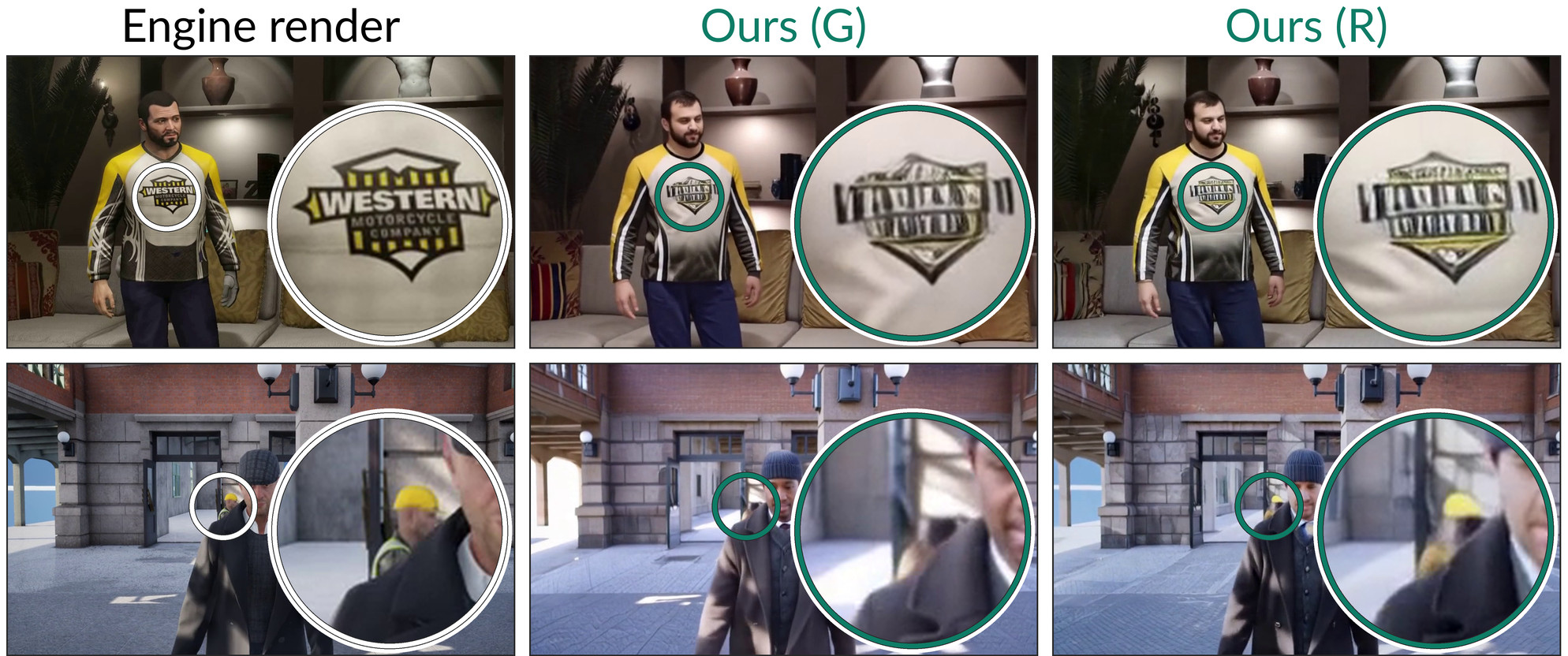}
    \caption{\textbf{Long rollouts and failure cases.} Top: a 30\,s rollout
    from engine renders and G-buffers stays consistent far beyond the 41
    training frames. Bottom: both modes garble a logo (SAIL-VOS); in a busy
    scene (NeuRender-Unreal), the G-buffer mode drops a partly occluded worker
    and the engine-render mode blurs it. (G)/(R): G-buffer/engine-render mode.}
    \label{fig:failures}\label{fig:long_main}
\end{figure}

\begin{figure}[!tbp]
    \centering
    \includegraphics[width=0.92\columnwidth]{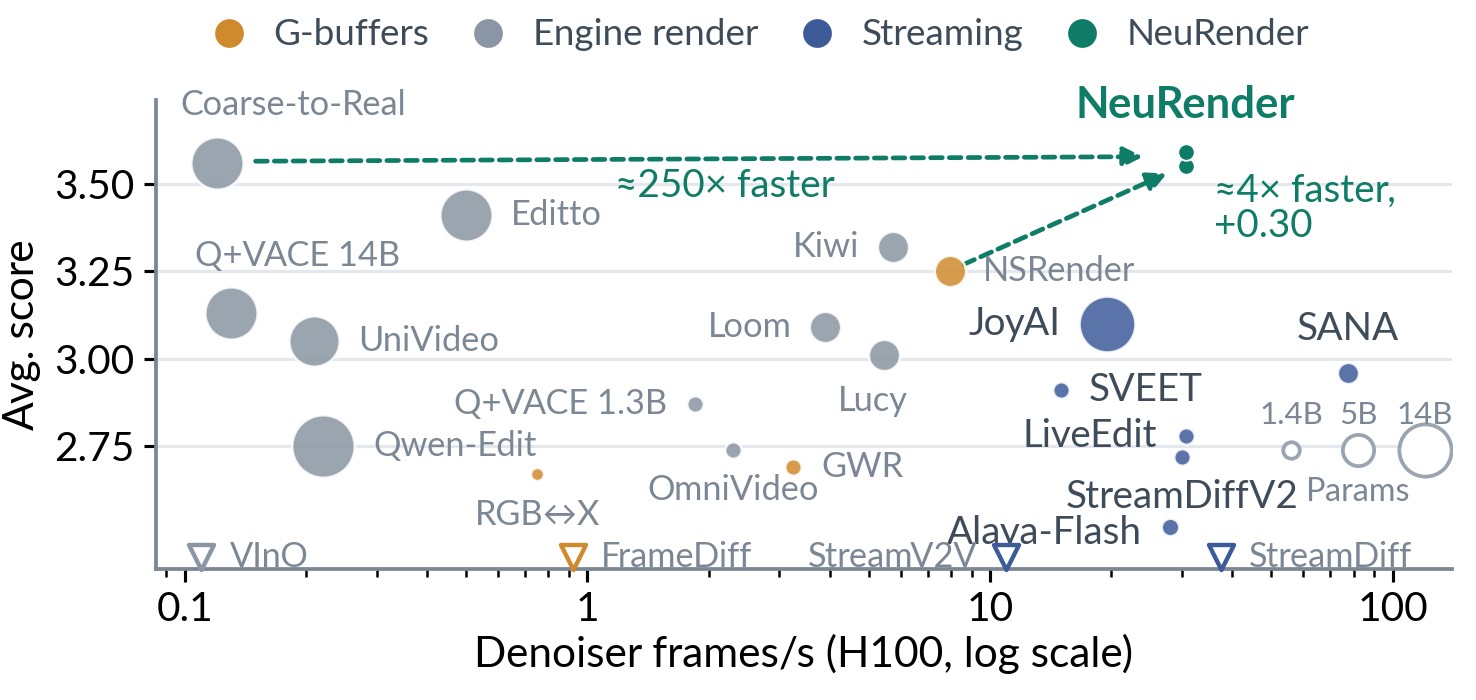}
    \vspace{-4pt}
    \caption{\textbf{Speed versus quality.} Avg., diffusion-denoiser frames/s, and parameters (marker area) from Tab.~\ref{tab:main_results};
    VInO (1.94), FrameDiffuser (1.99), StreamV2V (2.05), and StreamDiffusion (1.62) lie at the bottom.}
    \label{fig:speed_quality}
\end{figure}

\paragraph{Efficiency and long rollouts.}\label{sec:efficiency}
On one H100 GPU, NeuRender's DiT denoiser runs at 30.58 frames/s in both modes,
matching LiveEdit, which shares its backbone; NeuRender is the only method combining a
streaming rate with the top overall score (Fig.~\ref{fig:speed_quality}).
It also renders 30\,s videos (450 frames), far beyond
its 41 training frames (Fig.~\ref{fig:long_main}).

\paragraph{Limitations and future work.}
NeuRender generates video at $832\times480$, which limits the finest detail it
can reproduce. Small structures such as thin geometry, fine textures, and
distant objects can blur or vanish, and printed text such as signs and logos
is often illegible or lost (Fig.~\ref{fig:failures}). Future work includes
higher-resolution generation, for example with a super-resolution stage or
a higher-compression VAE, to recover these details.

\paragraph{Conclusion.}
We presented \paper, a single four-step streaming generative renderer that
turns full or partial G-buffers or an engine render into photorealistic
video. Across four benchmarks, it balances realism and input fidelity better
than recent methods, and joint training improves fidelity and depth error
over separately trained single-mode models. The key enabler is data:
deriving both engine signals from real videos provides paired supervision at
scale, and results on NeuRender-Unreal suggest that this supervision
transfers to native engine exports.

\paragraph{LLM Usage Statement.}
We used Claude and GPT only to polish the writing of this paper, improving the
grammar, wording, and readability of the text in all sections. All research
ideas, methods, experiments, and results are by the authors, who reviewed all
text and take full responsibility for the content of this paper.
\FloatBarrier
{
    \small
    \bibliographystyle{ieeenat_fullname}
    \bibliography{main}

\begin{thebibliography}{79}
\providecommand{\natexlab}[1]{#1}
\providecommand{\url}[1]{\texttt{#1}}
\expandafter\ifx\csname urlstyle\endcsname\relax
  \providecommand{\doi}[1]{doi: #1}\else
  \providecommand{\doi}{doi: \begingroup \urlstyle{rm}\Url}\fi

\bibitem[Akenine-M{\"o}ller et~al.(2018)Akenine-M{\"o}ller, Haines, Hoffman,
  Pesce, Iwanicki, and Hillaire]{akenine2018realtime}
Tomas Akenine-M{\"o}ller, Eric Haines, Naty Hoffman, Angelo Pesce, Micha{\l}
  Iwanicki, and S{\'e}bastien Hillaire.
\newblock \emph{{Real-Time Rendering}}.
\newblock CRC Press, 4th edition, 2018.

\bibitem[Bai et~al.(2025{\natexlab{a}})Bai, Xia, Fu, Wang, Mu, Cao, Liu, Hu,
  Bai, Wan, and Zhang]{bai2025recammaster}
Jianhong Bai, Menghan Xia, Xiao Fu, Xintao Wang, Lianrui Mu, Jinwen Cao, Zuozhu
  Liu, Haoji Hu, Xiang Bai, Pengfei Wan, and Di Zhang.
\newblock {ReCamMaster: Camera-Controlled Generative Rendering from A Single
  Video}.
\newblock \emph{arXiv preprint arXiv:2503.11647}, 2025{\natexlab{a}}.

\bibitem[Bai et~al.(2026{\natexlab{a}})Bai, Wang, Ouyang, Yu, Wang, Wang,
  Cheng, Ma, Zeng, Liu, et~al.]{bai2026scaling}
Qingyan Bai, Qiuyu Wang, Hao Ouyang, Yue Yu, Hanlin Wang, Wen Wang, Ka~Leong
  Cheng, Shuailei Ma, Yanhong Zeng, Zichen Liu, et~al.
\newblock Scaling instruction-based video editing with a high-quality synthetic
  dataset.
\newblock In \emph{CVPR}, 2026{\natexlab{a}}.

\bibitem[Bai et~al.(2025{\natexlab{b}})Bai, Chen, Liu, Wang, Ge, Song, Dang,
  Wang, Wang, Tang, Zhong, Zhu, Yang, Li, Wan, Wang, Ding, Fu, Xu, Ye, Zhang,
  Xie, Cheng, Zhang, Yang, Xu, and Lin]{qwen25vl2025}
Shuai Bai, Keqin Chen, Xuejing Liu, Jialin Wang, Wenbin Ge, Sibo Song, Kai
  Dang, Peng Wang, Shijie Wang, Jun Tang, Humen Zhong, Yuanzhi Zhu, Mingkun
  Yang, Zhaohai Li, Jianqiang Wan, Pengfei Wang, Wei Ding, Zheren Fu, Yiheng
  Xu, Jiabo Ye, Xi Zhang, Tianbao Xie, Zesen Cheng, Hang Zhang, Zhibo Yang,
  Haiyang Xu, and Junyang Lin.
\newblock Qwen2.5-vl technical report.
\newblock \emph{arXiv preprint arXiv:2502.13923}, 2025{\natexlab{b}}.

\bibitem[Bai et~al.(2026{\natexlab{b}})Bai, Gandelsman, Gharbi, and
  Huang]{bai2026qwen}
Yunpeng Bai, Yossi Gandelsman, Micha{\"e}l Gharbi, and Qixing Huang.
\newblock {Instruction-Based Video Editing by Repurposing an Image Editing
  Model}.
\newblock \emph{arXiv preprint arXiv:2608.14790}, 2026{\natexlab{b}}.

\bibitem[Barrow and Tenenbaum(1978)]{barrow1978recovering}
H.~G. Barrow and J.~M. Tenenbaum.
\newblock Recovering intrinsic scene characteristics from images.
\newblock In \emph{Computer Vision Systems}, pages 3--26. 1978.

\bibitem[Beisswenger et~al.(2025)Beisswenger, Dihlmann, and
  Lensch]{beisswenger2025framediffuser}
Ole Beisswenger, Jan-Niklas Dihlmann, and Hendrik P.~A. Lensch.
\newblock {FrameDiffuser: G-Buffer-Conditioned Diffusion for Neural Forward
  Frame Rendering}.
\newblock \emph{arXiv preprint arXiv:2512.16670}, 2025.

\bibitem[Bitterli et~al.(2020)Bitterli, Wyman, Pharr, Shirley, Lefohn, and
  Jarosz]{bitterli2020restir}
Benedikt Bitterli, Chris Wyman, Matt Pharr, Peter Shirley, Aaron Lefohn, and
  Wojciech Jarosz.
\newblock {Spatiotemporal Reservoir Resampling for Real-Time Ray Tracing with
  Dynamic Direct Lighting}.
\newblock \emph{ACM TOG}, 39\penalty0 (4), 2020.

\bibitem[Blattmann et~al.(2023)Blattmann, Dockhorn, Kulal, Mendelevitch,
  Kilian, Lorenz, Levi, English, Voleti, Letts, Jampani, and
  Rombach]{blattmann2023stablevideo}
Andreas Blattmann, Tim Dockhorn, Sumith Kulal, Daniel Mendelevitch, Maciej
  Kilian, Dominik Lorenz, Yam Levi, Zion English, Vikram Voleti, Adam Letts,
  Varun Jampani, and Robin Rombach.
\newblock {Stable Video Diffusion: Scaling Latent Video Diffusion Models to
  Large Datasets}.
\newblock \emph{arXiv preprint arXiv:2311.15127}, 2023.

\bibitem[Cai et~al.(2023)Cai, Ceylan, Gadelha, Huang, Wang, and
  Wetzstein]{cai2023generativerendering}
Shengqu Cai, Duygu Ceylan, Matheus Gadelha, Chun-Hao~Paul Huang, Tuanfeng~Yang
  Wang, and Gordon Wetzstein.
\newblock {Generative Rendering: Controllable 4D-Guided Video Generation with
  2D Diffusion Models}.
\newblock \emph{arXiv preprint arXiv:2312.01409}, 2023.

\bibitem[Chen et~al.(2024{\natexlab{a}})Chen, Monso, Du, Simchowitz, Tedrake,
  and Sitzmann]{chen2024diffusionforcing}
Boyuan Chen, Diego~Marti Monso, Yilun Du, Max Simchowitz, Russ Tedrake, and
  Vincent Sitzmann.
\newblock {Diffusion Forcing: Next-token Prediction Meets Full-Sequence
  Diffusion}.
\newblock \emph{arXiv preprint arXiv:2407.01392}, 2024{\natexlab{a}}.

\bibitem[Chen et~al.(2024{\natexlab{b}})Chen, Chen, Zhang, Wang, Liu, Zhou,
  Zhang, Wan, Zhou, and Sun]{chen2024mllm}
Dongping Chen, Ruoxi Chen, Shilin Zhang, Yaochen Wang, Yinuo Liu, Huichi Zhou,
  Qihui Zhang, Yao Wan, Pan Zhou, and Lichao Sun.
\newblock {MLLM}-as-a-judge: Assessing multimodal {LLM}-as-a-judge with
  vision-language benchmark.
\newblock In \emph{ICML}, 2024{\natexlab{b}}.

\bibitem[Chen et~al.(2026)Chen, He, Fu, Wan, Gai, and Ye]{chen2026vino}
Junyi Chen, Tong He, Zhoujie Fu, Pengfei Wan, Kun Gai, and Weicai Ye.
\newblock Vino: A unified visual generator with interleaved omnimodal context.
\newblock \emph{arXiv preprint arXiv:2601.02358}, 2026.

\bibitem[Cohen-Bar et~al.(2026)Cohen-Bar, Sobol, Bensadoun, Sheynin, Gafni,
  Patashnik, Cohen-Or, and Zohar]{cohenbar2026realmaster}
Dana Cohen-Bar, Ido Sobol, Raphael Bensadoun, Shelly Sheynin, Oran Gafni, Or
  Patashnik, Daniel Cohen-Or, and Amit Zohar.
\newblock Realmaster: Lifting rendered scenes into photorealistic video.
\newblock \emph{arXiv preprint arXiv:2603.23462}, 2026.

\bibitem[{DecartAI Team}(2025)]{decart2025lucyedit}
{DecartAI Team}.
\newblock Lucy edit: Open-weight text-guided video editing.
\newblock 2025.

\bibitem[Deering et~al.(1988)Deering, Winner, Schediwy, Duffy, and
  Hunt]{deering1988}
Michael Deering, Stephanie Winner, Bic Schediwy, Chris Duffy, and Neil Hunt.
\newblock {The triangle processor and normal vector shader}.
\newblock \emph{ACM SIGGRAPH Computer Graphics}, 22\penalty0 (4), 1988.

\bibitem[{Epic Games}(2025)]{unrealengine}
{Epic Games}.
\newblock {Unreal Engine}.
\newblock \url{https://www.unrealengine.com}, 2025.

\bibitem[Fang et~al.(2026{\natexlab{a}})Fang, Qian, Lu, Huang, Jiang, Wang,
  Song, Jiang, and Shou]{fang2026solarrenderer}
Guian Fang, Shengju Qian, Dongyue Lu, Junchao Huang, Lutao Jiang, Xin Wang,
  Yiren Song, Li Jiang, and Mike~Zheng Shou.
\newblock {SolarRenderer}: Few-step generative reference rendering.
\newblock \emph{arXiv preprint arXiv:2610.28630}, 2026{\natexlab{a}}.

\bibitem[Fang et~al.(2025)Fang, Sun, Zhang, Wu, Xu, Zhang, Wang, Wetzstein, and
  Lin]{fang2025relightvid}
Ye Fang, Zeyi Sun, Shangzhan Zhang, Tong Wu, Yinghao Xu, Pan Zhang, Jiaqi Wang,
  Gordon Wetzstein, and Dahua Lin.
\newblock {RelightVid: Temporal-Consistent Diffusion Model for Video
  Relighting}.
\newblock \emph{arXiv preprint arXiv:2501.16330}, 2025.

\bibitem[Fang et~al.(2026{\natexlab{b}})Fang, Wu, Deschaintre, Ceylan,
  Georgiev, Huang, Hu, Chen, and Wang]{fang2026v}
Ye Fang, Tong Wu, Valentin Deschaintre, Duygu Ceylan, Iliyan Georgiev,
  Chun-Hao~Paul Huang, Yiwei Hu, Xuelin Chen, and Tuanfeng~Yang Wang.
\newblock {V-RGBX}: Video editing with accurate controls over intrinsic
  properties.
\newblock In \emph{CVPR}, 2026{\natexlab{b}}.

\bibitem[Feng et~al.(2026)Feng, Li, Yang, Xi, Li, Li, Zhang, Yang, Peng, Han,
  et~al.]{feng2026streamdiffusionv2}
Tianrui Feng, Zhi Li, Shuo Yang, Haocheng Xi, Muyang Li, Xiuyu Li, Lvmin Zhang,
  Keting Yang, Kelly Peng, Song Han, et~al.
\newblock Streamdiffusionv2: A streaming system for dynamic and interactive
  video generation.
\newblock \emph{Proceedings of Machine Learning and Systems}, 2026.

\bibitem[Gomez-Nogales et~al.(2026)Gomez-Nogales, Hong, Ge, Zhuang,
  Comino-Trinidad, Casas, and Zhou]{gomez2026coarse}
Gonzalo Gomez-Nogales, Yicong Hong, Chongjian Ge, Peiye Zhuang, Marc
  Comino-Trinidad, Dan Casas, and Yi Zhou.
\newblock Coarse-to-real: Generative rendering for populated dynamic scenes.
\newblock \emph{arXiv preprint arXiv:2601.22301}, 2026.

\bibitem[G{\'o}mez-Nogales et~al.(2026)G{\'o}mez-Nogales, Lu, Zhuang, Zhou, and
  Zhou]{gomeznogales2026c2rsharp}
Gonzalo G{\'o}mez-Nogales, Daohan Lu, Peiye Zhuang, Tinghui Zhou, and Yi Zhou.
\newblock Pair-free coarse-to-real video generation via real-to-coarse image
  supervision.
\newblock \emph{arXiv preprint arXiv:2610.28954}, 2026.

\bibitem[Haines and Akenine-M{\"o}ller(2019)]{haines2019raytracinggems}
Eric Haines and Tomas Akenine-M{\"o}ller, editors.
\newblock \emph{{Ray Tracing Gems}}.
\newblock Apress, 2019.

\bibitem[Ho et~al.(2022)Ho, Salimans, Gritsenko, Chan, Norouzi, and
  Fleet]{ho2022videodiffusion}
Jonathan Ho, Tim Salimans, Alexey Gritsenko, William Chan, Mohammad Norouzi,
  and David~J. Fleet.
\newblock {Video Diffusion Models}.
\newblock \emph{arXiv preprint arXiv:2204.03458}, 2022.

\bibitem[Hoffman et~al.(2017)Hoffman, Tzeng, Park, Zhu, Isola, Saenko, Efros,
  and Darrell]{hoffman2018cycada}
Judy Hoffman, Eric Tzeng, Taesung Park, Jun-Yan Zhu, Phillip Isola, Kate
  Saenko, Alexei~A. Efros, and Trevor Darrell.
\newblock {CyCADA: Cycle-Consistent Adversarial Domain Adaptation}.
\newblock \emph{arXiv preprint arXiv:1711.03213}, 2017.

\bibitem[Hu et~al.(2025)Hu, Gao, Li, Zhao, Cun, Zhang, Quan, and
  Shan]{hu2025-DepthCrafter}
Wenbo Hu, Xiangjun Gao, Xiaoyu Li, Sijie Zhao, Xiaodong Cun, Yong Zhang, Long
  Quan, and Ying Shan.
\newblock Depthcrafter: Generating consistent long depth sequences for
  open-world videos.
\newblock In \emph{CVPR}, 2025.

\bibitem[Hu et~al.(2026)Hu, Li, He, and Liu]{hu2026streamingvideoeditingeasy}
Yujia Hu, Jiajun Li, Zihao He, and Songhua Liu.
\newblock Streaming video editing with easy adaptation.
\newblock \emph{arXiv preprint arXiv:2609.24788}, 2026.

\bibitem[Hu et~al.(2019)Hu, Chen, Hui, Huang, and Schwing]{hu2019sailvos}
Yuan-Ting Hu, Hong-Shuo Chen, Kexin Hui, Jia-Bin Huang, and Alexander~G.
  Schwing.
\newblock Sail-vos: Semantic amodal instance level video object segmentation -
  a synthetic dataset and baselines.
\newblock In \emph{Proceedings of the IEEE/CVF Conference on Computer Vision
  and Pattern Recognition (CVPR)}, pages 3105--3115, 2019.

\bibitem[Huang et~al.(2025)Huang, Li, He, Zhou, and Shechtman]{selfforcing}
Xun Huang, Zhengqi Li, Guande He, Mingyuan Zhou, and Eli Shechtman.
\newblock Self forcing: Bridging the train-test gap in autoregressive video
  diffusion.
\newblock In \emph{NeurIPS}, 2025.

\bibitem[Huang et~al.(2026)Huang, Wang, Tan, Yu, Zhang, Zheng, Liu, Chuang, and
  Zhang]{huang2026generative}
Zheng-Hui Huang, Zhixiang Wang, Jiaming Tan, Ruihan Yu, Yidan Zhang, Bo Zheng,
  Yu-Lun Liu, Yung-Yu Chuang, and Kaipeng Zhang.
\newblock Generative world renderer.
\newblock \emph{arXiv preprint arXiv:2604.02329}, 2026.

\bibitem[Isola et~al.(2017)Isola, Zhu, Zhou, and Efros]{isola2017pix2pix}
Phillip Isola, Jun-Yan Zhu, Tinghui Zhou, and Alexei~A. Efros.
\newblock {Image-to-Image Translation with Conditional Adversarial Networks}.
\newblock In \emph{IEEE Conference on Computer Vision and Pattern Recognition
  (CVPR)}, 2017.

\bibitem[Jiang et~al.(2025)Jiang, Han, Mao, Zhang, Pan, and Liu]{vace}
Zeyinzi Jiang, Zhen Han, Chaojie Mao, Jingfeng Zhang, Yulin Pan, and Yu Liu.
\newblock Vace: All-in-one video creation and editing.
\newblock In \emph{ICCV}, 2025.

\bibitem[Ki et~al.(2026)Ki, Zhang, Zheng, Wang, Zhu, Chen, Zhou, and
  Lu]{ki2026state}
Chan~Yan Ki, Yanran Zhang, Wenzhao Zheng, Xiaofeng Wang, Zheng Zhu, Lei Chen,
  Jie Zhou, and Jiwen Lu.
\newblock State world models: Execute the rules, generate the pixels.
\newblock \emph{arXiv preprint arXiv:2610.26811}, 2026.

\bibitem[Kodaira et~al.(2023)Kodaira, Xu, Hazama, Yoshimoto, Ohno, Mitsuhori,
  Sugano, Cho, Liu, Tomizuka, and Keutzer]{kodaira2023streamdiffusion}
Akio Kodaira, Chenfeng Xu, Toshiki Hazama, Takanori Yoshimoto, Kohei Ohno,
  Shogo Mitsuhori, Soichi Sugano, Hanying Cho, Zhijian Liu, Masayoshi Tomizuka,
  and Kurt Keutzer.
\newblock Streamdiffusion: A pipeline-level solution for real-time interactive
  generation.
\newblock \emph{arXiv preprint arXiv:2312.12491}, 2023.

\bibitem[Liang et~al.(2025{\natexlab{a}})Liang, Kodaira, Xu, Tomizuka, Keutzer,
  and Marculescu]{liang2025looking}
Feng Liang, Akio Kodaira, Chenfeng Xu, Masayoshi Tomizuka, Kurt Keutzer, and
  Diana Marculescu.
\newblock Looking backward: Streaming video-to-video translation with feature
  banks.
\newblock In \emph{ICLR}, 2025{\natexlab{a}}.

\bibitem[Liang et~al.(2025{\natexlab{b}})Liang, Gojcic, Ling, Munkberg,
  Hasselgren, Lin, Gao, Keller, Vijaykumar, Fidler, and
  Wang]{liang2025diffusionrenderer}
Ruofan Liang, Zan Gojcic, Huan Ling, Jacob Munkberg, Jon Hasselgren, Zhi-Hao
  Lin, Jun Gao, Alexander Keller, Nandita Vijaykumar, Sanja Fidler, and Zian
  Wang.
\newblock {DiffusionRenderer: Neural Inverse and Forward Rendering with Video
  Diffusion Models}.
\newblock In \emph{CVPR}, 2025{\natexlab{b}}.

\bibitem[Lin et~al.(2026{\natexlab{a}})Lin, Huang, Yang, Yang, Zhang, and
  Wang]{lin2026alayaflash}
Guixu Lin, Zheng-Hui Huang, Siqi Yang, Ming-Hsuan Yang, Kaipeng Zhang, and
  Zhixiang Wang.
\newblock Generative world renderer at the speed of play.
\newblock \emph{arXiv preprint arXiv:2607.18703}, 2026{\natexlab{a}}.

\bibitem[Lin et~al.(2026{\natexlab{b}})Lin, Liang, Zeng, Bai, Chen, and
  Shou]{lin2026kiwi}
Yiqi Lin, Guoqiang Liang, Ziyun Zeng, Zechen Bai, Yanzhe Chen, and Mike~Zheng
  Shou.
\newblock Kiwi-edit: Versatile video editing via instruction and reference
  guidance.
\newblock \emph{arXiv preprint arXiv:2603.02175}, 2026{\natexlab{b}}.

\bibitem[Lipman et~al.(2023)Lipman, Chen, Ben-Hamu, Nickel, and
  Le]{lipman2023flow}
Yaron Lipman, Ricky T.~Q. Chen, Heli Ben-Hamu, Maximilian Nickel, and Matt Le.
\newblock Flow matching for generative modeling.
\newblock In \emph{ICLR}, 2023.

\bibitem[Liu et~al.(2025{\natexlab{a}})Liu, Yuan, Dong, Xing, Wang, Zhao, Chen,
  and Wang]{liu2025unilumos}
Pengwei Liu, Hangjie Yuan, Bo Dong, Jiazheng Xing, Jinwang Wang, Rui Zhao,
  Weihua Chen, and Fan Wang.
\newblock {UniLumos: Fast and Unified Image and Video Relighting with
  Physics-Plausible Feedback}.
\newblock In \emph{Advances in Neural Information Processing Systems},
  2025{\natexlab{a}}.

\bibitem[Liu et~al.(2026)Liu, Ouyang, Lan, Wang, and
  Zhang]{liu2026anygamerenderer}
Ruicong Liu, Liangyang Ouyang, Fengbo Lan, Zhixiang Wang, and Kaipeng Zhang.
\newblock {AnyGameRenderer: Entity-Consistent Generative Rendering Across Games
  and an Entity-Level Benchmark}.
\newblock \emph{arXiv preprint arXiv:2610.31466}, 2026.

\bibitem[Liu et~al.(2025{\natexlab{b}})Liu, Chen, Huang, Xu, Zhang, Ye, Li,
  Cao, Li, Zhao, and Liu]{liu2025lightx}
Tianqi Liu, Zhaoxi Chen, Zihao Huang, Shaocong Xu, Saining Zhang, Chongjie Ye,
  Bohan Li, Zhiguo Cao, Wei Li, Hao Zhao, and Ziwei Liu.
\newblock {Light-X: Generative 4D Video Rendering with Camera and Illumination
  Control}.
\newblock \emph{arXiv preprint arXiv:2512.05115}, 2025{\natexlab{b}}.

\bibitem[Liu et~al.(2023)Liu, Gong, and Liu]{liu2023rectified}
Xingchao Liu, Chengyue Gong, and Qiang Liu.
\newblock Flow straight and fast: Learning to generate and transfer data with
  rectified flow.
\newblock In \emph{ICLR}, 2023.

\bibitem[Lu et~al.(2026)Lu, Liao, Wang, Peng, and Dong]{lu2026neuralsrender}
Yipeng Lu, Youqi Liao, Zhenyu Wang, Yuning Peng, and Zhen Dong.
\newblock Neuralsrender: G-buffer guided video diffusion for sim-to-real
  rendering.
\newblock \emph{arXiv preprint arXiv:2610.29200}, 2026.

\bibitem[Nalbach et~al.(2017)Nalbach, Arabadzhiyska, Mehta, Seidel, and
  Ritschel]{Nalbach2016DeepSC}
Oliver Nalbach, Elena Arabadzhiyska, Dushyant Mehta, Hans-Peter Seidel, and
  Tobias Ritschel.
\newblock Deep shading: Convolutional neural networks for screen space shading.
\newblock \emph{Computer Graphics Forum}, 36\penalty0 (4):\penalty0 65--78,
  2017.

\bibitem[{NVIDIA}(2025)]{nvidia2025worldsimulation}
{NVIDIA}.
\newblock {World Simulation with Video Foundation Models for Physical AI}.
\newblock \emph{arXiv preprint arXiv:2511.00062}, 2025.

\bibitem[Park et~al.(2019)Park, Liu, Wang, and Zhu]{park2019spade}
Taesung Park, Ming-Yu Liu, Ting-Chun Wang, and Jun-Yan Zhu.
\newblock {Semantic Image Synthesis With Spatially-Adaptive Normalization}.
\newblock In \emph{2019 IEEE/CVF Conference on Computer Vision and Pattern
  Recognition (CVPR)}, pages 2332--2341, 2019.

\bibitem[Pharr et~al.(2023)Pharr, Jakob, and Humphreys]{pharr2023pbrt}
Matt Pharr, Wenzel Jakob, and Greg Humphreys.
\newblock \emph{{Physically Based Rendering: From Theory to Implementation}}.
\newblock MIT Press, 4th edition, 2023.

\bibitem[Richter et~al.(2016)Richter, Vineet, Roth, and
  Koltun]{richter2016playing}
Stephan~R. Richter, Vibhav Vineet, Stefan Roth, and Vladlen Koltun.
\newblock {Playing for Data: Ground Truth from Computer Games}.
\newblock In \emph{European Conference on Computer Vision (ECCV)}, pages
  102--118, 2016.

\bibitem[Richter et~al.(2021)Richter, AlHaija, and
  Koltun]{richter2021photorealism}
Stephan~R. Richter, Hassan~Abu AlHaija, and Vladlen Koltun.
\newblock {Enhancing Photorealism Enhancement}.
\newblock \emph{arXiv preprint arXiv:2105.04619}, 2021.

\bibitem[Saito and Takahashi(1990)]{saito1990}
Takafumi Saito and Tokiichiro Takahashi.
\newblock {Comprehensible rendering of 3-D shapes}.
\newblock \emph{ACM SIGGRAPH Computer Graphics}, 24\penalty0 (4), 1990.

\bibitem[Somepalli et~al.(2024)Somepalli, Gupta, Gupta, Palta, Goldblum,
  Geiping, Shrivastava, and Goldstein]{somepalli2024measuring}
Gowthami Somepalli, Anubhav Gupta, Kamal Gupta, Shramay Palta, Micah Goldblum,
  Jonas Geiping, Abhinav Shrivastava, and Tom Goldstein.
\newblock Measuring style similarity in diffusion models.
\newblock \emph{arXiv preprint arXiv:2404.01292}, 2024.

\bibitem[Tan et~al.(2025)Tan, Yang, Qin, Gong, Yang, and Li]{tan2025omni}
Zhiyu Tan, Hao Yang, Luozheng Qin, Jia Gong, Mengping Yang, and Hao Li.
\newblock Omni-video: Democratizing unified video understanding and generation.
\newblock \emph{arXiv preprint arXiv:2507.06119}, 2025.

\bibitem[{Team Wan} et~al.(2025){Team Wan}, Wang, Ai, Wen, Mao, Xie, Chen, Yu,
  Zhao, et~al.]{wan}
{Team Wan}, Ang Wang, Baole Ai, Bin Wen, Chaojie Mao, Chen-Wei Xie, Di Chen,
  Feiwu Yu, Haiming Zhao, et~al.
\newblock Wan: Open and advanced large-scale video generative models.
\newblock \emph{arXiv preprint arXiv:2503.20314}, 2025.

\bibitem[Tewari et~al.(2020)Tewari, Fried, Thies, Sitzmann, Lombardi,
  Sunkavalli, Martin-Brualla, Simon, Saragih, Nießner, Pandey, Fanello,
  Wetzstein, Zhu, Theobalt, Agrawala, Shechtman, Goldman, and
  Zollhöfer]{tewari2020state}
Ayush Tewari, Ohad Fried, Justus Thies, Vincent Sitzmann, Stephen Lombardi,
  Kalyan Sunkavalli, Ricardo Martin-Brualla, Tomas Simon, Jason Saragih,
  Matthias Nießner, Rohit Pandey, Sean Fanello, Gordon Wetzstein, Jun-Yan Zhu,
  Christian Theobalt, Maneesh Agrawala, Eli Shechtman, Dan~B Goldman, and
  Michael Zollhöfer.
\newblock {State of the Art on Neural Rendering}.
\newblock \emph{Computer Graphics Forum (Eurographics State-of-the-Art
  Report)}, 2020.

\bibitem[Thies et~al.(2019)Thies, Zollhöfer, and Nießner]{thies2019deferred}
Justus Thies, Michael Zollhöfer, and Matthias Nießner.
\newblock {Deferred neural rendering}.
\newblock \emph{ACM Transactions on Graphics}, 38\penalty0 (4), 2019.

\bibitem[{Unity Technologies}(2025)]{unity}
{Unity Technologies}.
\newblock {Unity}.
\newblock \url{https://unity.com}, 2025.

\bibitem[Wang et~al.(2018{\natexlab{a}})Wang, Liu, Zhu, Liu, Tao, Kautz, and
  Catanzaro]{wang2018vid2vid}
Ting-Chun Wang, Ming-Yu Liu, Jun-Yan Zhu, Guilin Liu, Andrew Tao, Jan Kautz,
  and Bryan Catanzaro.
\newblock {Video-to-Video Synthesis}.
\newblock In \emph{Advances in Neural Information Processing Systems
  (NeurIPS)}, 2018{\natexlab{a}}.

\bibitem[Wang et~al.(2018{\natexlab{b}})Wang, Liu, Zhu, Tao, Kautz, and
  Catanzaro]{wang2018pix2pixhd}
Ting-Chun Wang, Ming-Yu Liu, Jun-Yan Zhu, Andrew Tao, Jan Kautz, and Bryan
  Catanzaro.
\newblock {High-Resolution Image Synthesis and Semantic Manipulation with
  Conditional GANs}.
\newblock In \emph{2018 IEEE/CVF Conference on Computer Vision and Pattern
  Recognition}, pages 8798--8807, 2018{\natexlab{b}}.

\bibitem[Wang et~al.(2026)Wang, Zhao, Zhan, and Ma]{wang2026liveedit}
Xinyu Wang, Chongbo Zhao, Fangneng Zhan, and Yue Ma.
\newblock Liveedit: Towards real-time diffusion-based streaming video editing.
\newblock \emph{arXiv preprint arXiv:2606.26740}, 2026.

\bibitem[Wei et~al.(2026)Wei, Liu, Ye, Wang, Wang, Wan, Gai, and
  Chen]{wei2026univideo}
Cong Wei, Quande Liu, Zixuan Ye, Qiulin Wang, Xintao Wang, Pengfei Wan, Kun
  Gai, and Wenhu Chen.
\newblock Univideo: Unified understanding, generation, and editing for videos.
\newblock In \emph{ICLR}, 2026.

\bibitem[Wu et~al.(2025)Wu, Li, Zhou, Lin, Gao, Yan, ming Yin, Bai, Xu, Chen,
  Chen, Tang, Zhang, Wang, Yang, Yu, Cheng, Liu, Li, Zhang, Meng, Wei, Ni,
  Chen, Cao, Peng, Qu, Wu, Wang, Yu, Wen, Feng, Xu, Wang, Zhang, Zhu, Wu, Cai,
  and Liu]{wu2025qwenimagetechnicalreport}
Chenfei Wu, Jiahao Li, Jingren Zhou, Junyang Lin, Kaiyuan Gao, Kun Yan, Sheng
  ming Yin, Shuai Bai, Xiao Xu, Yilei Chen, Yuxiang Chen, Zecheng Tang, Zekai
  Zhang, Zhengyi Wang, An Yang, Bowen Yu, Chen Cheng, Dayiheng Liu, Deqing Li,
  Hang Zhang, Hao Meng, Hu Wei, Jingyuan Ni, Kai Chen, Kuan Cao, Liang Peng,
  Lin Qu, Minggang Wu, Peng Wang, Shuting Yu, Tingkun Wen, Wensen Feng,
  Xiaoxiao Xu, Yi Wang, Yichang Zhang, Yongqiang Zhu, Yujia Wu, Yuxuan Cai, and
  Zenan Liu.
\newblock Qwen-image technical report, 2025.

\bibitem[Wu et~al.(2026)Wu, Lian, Yang, Hao, Tian, Tong, Zhu, Chen, Qi, Zhang,
  et~al.]{wu2026loomvideo}
Jianzong Wu, Hao Lian, Jiongfan Yang, Dachao Hao, Ye Tian, Yunhai Tong,
  Jingyuan Zhu, Biaolong Chen, Qiaosong Qi, Aixi Zhang, et~al.
\newblock Loomvideo: Unifying multimodal inputs into video generation and
  editing.
\newblock \emph{arXiv preprint arXiv:2606.06042}, 2026.

\bibitem[Xiao et~al.(2026)Xiao, Dai, Qin, Song, Zhang, Xu, Chen, Li, Zhang,
  Zhang, Zhang, Zhang, Yuan, Li, Lu, Fu, Zhao, Han, Huang, Li, Ma, Huang, Qi,
  Huang, and Duan]{xiao2026joyaivideoedit}
Yicheng Xiao, Wenxun Dai, Xinran Qin, Lin Song, Maoquan Zhang, Hang Xu, Yukang
  Chen, Yitong Li, Guohui Zhang, Yuan Zhang, Xuying Zhang, Tommy Zhang,
  Jianlong Yuan, Peihao Li, Shuai Lu, Siming Fu, Chuyang Zhao, Xin Han, Jie
  Huang, Wenbo Li, Guoqing Ma, Wei Huang, Xiaojuan Qi, Haoyang Huang, and Nan
  Duan.
\newblock Joyai-video-edit: Real-time open-ended video editing with
  autoregressive diffusion.
\newblock \emph{arXiv preprint arXiv:2608.03974}, 2026.

\bibitem[Yang et~al.(2025)Yang, Li, Yang, et~al.]{yang2025qwen3}
An Yang, Anfeng Li, Baosong Yang, et~al.
\newblock Qwen3 technical report.
\newblock \emph{arXiv preprint arXiv:2505.09388}, 2025.

\bibitem[Yin et~al.(2024{\natexlab{a}})Yin, Gharbi, Park, Zhang, Shechtman,
  Durand, and Freeman]{Yin2024ImprovedDM}
Tianwei Yin, Michael Gharbi, Taesung Park, Richard Zhang, Eli Shechtman,
  Fr{\'e}do Durand, and William~T. Freeman.
\newblock Improved distribution matching distillation for fast image synthesis.
\newblock \emph{ArXiv}, abs/2405.14867, 2024{\natexlab{a}}.

\bibitem[Yin et~al.(2024{\natexlab{b}})Yin, Gharbi, Zhang, Shechtman, Durand,
  Freeman, and Park]{dmd}
Tianwei Yin, Micha{\"e}l Gharbi, Richard Zhang, Eli Shechtman, Fredo Durand,
  William~T. Freeman, and Taesung Park.
\newblock One-step diffusion with distribution matching distillation.
\newblock In \emph{CVPR}, 2024{\natexlab{b}}.

\bibitem[Yin et~al.(2025)Yin, Zhang, Zhang, Freeman, Durand, Shechtman, and
  Huang]{causvid}
Tianwei Yin, Qiang Zhang, Richard Zhang, William~T. Freeman, Fredo Durand, Eli
  Shechtman, and Xun Huang.
\newblock From slow bidirectional to fast autoregressive video diffusion
  models.
\newblock In \emph{CVPR}, 2025.

\bibitem[Zeng et~al.(2024)Zeng, Deschaintre, Georgiev, Hold-Geoffroy, Hu, Luan,
  Yan, and Ha{\v{s}}an]{zeng2024rgb}
Zheng Zeng, Valentin Deschaintre, Iliyan Georgiev, Yannick Hold-Geoffroy, Yiwei
  Hu, Fujun Luan, Ling-Qi Yan, and Milo{\v{s}} Ha{\v{s}}an.
\newblock Rgb $\leftrightarrow$ x: Image decomposition and synthesis using
  material-and lighting-aware diffusion models.
\newblock In \emph{SIGGRAPH}, 2024.

\bibitem[Zeng et~al.(2026)Zeng, Salvi, Wu, Nov{\'a}k, Lin, Hadadan, Sheng,
  Pottorff, Liu, Ramamoorthi, et~al.]{zeng2026rgbx}
Zheng Zeng, Marco Salvi, Lifan Wu, Jan Nov{\'a}k, Daqi Lin, Saeed Hadadan,
  Yichen Sheng, Robert Pottorff, Shiqiu Liu, Ravi Ramamoorthi, et~al.
\newblock Rgbx-next: Towards realistic generative rendering from g-buffers.
\newblock \emph{arXiv preprint arXiv:2608.13929}, 2026.

\bibitem[Zhang et~al.(2023)Zhang, Rao, and Agrawala]{controlnet}
Lvmin Zhang, Anyi Rao, and Maneesh Agrawala.
\newblock Adding conditional control to text-to-image diffusion models.
\newblock In \emph{ICCV}, 2023.

\bibitem[Zhang et~al.(2025)Zhang, Cai, Li, Wetzstein, and
  Agrawala]{Zhang2025FrameCP}
Lvmin Zhang, Shengqu Cai, Muyang Li, Gordon Wetzstein, and Maneesh Agrawala.
\newblock Frame context packing and drift prevention in next-frame-prediction
  video diffusion models.
\newblock \emph{NeurIPS}, 2025.

\bibitem[Zhang et~al.(2026)Zhang, Liu, Schroers, and
  Zhang]{zhang2026renderflow}
Shenghao Zhang, Runtao Liu, Christopher Schroers, and Yang Zhang.
\newblock {RenderFlow: Single-Step Neural Rendering via Flow Matching}.
\newblock \emph{arXiv preprint arXiv:2601.06928}, 2026.

\bibitem[Zhao et~al.(2026)Zhao, Pan, He, Yu, Chen, Ye, Liu, Xie, and
  Han]{zhao2026sana}
Yuyang Zhao, Yicheng Pan, Qiyuan He, Jincheng Yu, Junsong Chen, Tian Ye, Haozhe
  Liu, Enze Xie, and Song Han.
\newblock Sana-streaming: Real-time streaming video editing with hybrid
  diffusion transformer.
\newblock \emph{arXiv preprint arXiv:2605.30409}, 2026.

\bibitem[Zheng et~al.(2023)Zheng, Chiang, Sheng, Zhuang, Wu, Zhuang, Lin, Li,
  Li, Xing, Zhang, Gonzalez, and Stoica]{zheng2023judging}
Lianmin Zheng, Wei-Lin Chiang, Ying Sheng, Siyuan Zhuang, Zhanghao Wu, Yonghao
  Zhuang, Zi Lin, Zhuohan Li, Dacheng Li, Eric~P. Xing, Hao Zhang, Joseph~E.
  Gonzalez, and Ion Stoica.
\newblock Judging {LLM}-as-a-judge with {MT-Bench} and chatbot arena.
\newblock In \emph{NeurIPS Datasets and Benchmarks}, 2023.

\bibitem[Zhou et~al.(2025{\natexlab{a}})Zhou, Bu, Ling, Zhang, Wu, Huang, Li,
  Dong, Zang, Cao, et~al.]{zhou2025lightavideo}
Yujie Zhou, Jiazi Bu, Pengyang Ling, Pan Zhang, Tong Wu, Qidong Huang, Jinsong
  Li, Xiaoyi Dong, Yuhang Zang, Yuhang Cao, et~al.
\newblock {Light-A-Video: Training-free Video Relighting via Progressive Light
  Fusion}.
\newblock \emph{arXiv preprint arXiv:2502.08590}, 2025{\natexlab{a}}.

\bibitem[Zhou et~al.(2025{\natexlab{b}})Zhou, Wang, Zhou, Chang, Guo, Li, Ma,
  Li, Wang, Zhu, Liu, Liu, Yang, Fu, Chen, Shen, Pang, Zhang, and
  He]{zhou2025omniworld}
Yang Zhou, Yifan Wang, Jianjun Zhou, Wenzheng Chang, Haoyu Guo, Zizun Li,
  Kaijing Ma, Xinyue Li, Yating Wang, Haoyi Zhu, Mingyu Liu, Dingning Liu,
  Jiange Yang, Zhoujie Fu, Junyi Chen, Chunhua Shen, Jiangmiao Pang, Kaipeng
  Zhang, and Tong He.
\newblock Omniworld: A multi-domain and multi-modal dataset for 4d world
  modeling.
\newblock \emph{arXiv preprint arXiv:2509.12201}, 2025{\natexlab{b}}.

\bibitem[Zhu et~al.(2017)Zhu, Park, Isola, and Efros]{zhu2017cyclegan}
Jun-Yan Zhu, Taesung Park, Phillip Isola, and Alexei~A. Efros.
\newblock {Unpaired Image-to-Image Translation Using Cycle-Consistent
  Adversarial Networks}.
\newblock In \emph{2017 IEEE International Conference on Computer Vision
  (ICCV)}, pages 2242--2251, 2017.

\end{thebibliography}
}
\restoreMainFloatLayout

\end{document}